\pdfoutput=1

\documentclass[10pt,twocolumn,letterpaper]{article}

\PassOptionsToPackage{table}{xcolor}

\usepackage[pagenumbers]{cvpr}

\usepackage{amsthm}
\newtheorem{theorem}{Theorem}
\newtheorem{lemma}{Lemma}
\newtheorem{definition}{Definition}
\usepackage{nicefrac}
\usepackage{microtype}
\usepackage{float}
\usepackage{placeins}
\usepackage{multirow}
\usepackage{makecell}
\usepackage{algorithm}
\usepackage{algpseudocode}

\usepackage{pifont}

\definecolor{cvprblue}{rgb}{0.21,0.49,0.74}
\usepackage[pagebackref,breaklinks,colorlinks,allcolors=cvprblue]{hyperref}

\title{Every Token Counts: Mass-Preserving Visual Token Compression for Video LLMs}

\author{
Huacong Tang$^{1}$ \quad Fang Sun$^{2}$ \quad Zhou Ziheng$^{2}$ \quad Ying Nian Wu$^{2}$\\
Demetri Terzopoulos$^{2}$ \quad Yizhou Sun$^{2}$ \quad Hao Ji$^{1,\dagger}$\\
{\normalsize $^{1}$University of Southern California \qquad $^{2}$University of California, Los Angeles}\\
{\small \texttt{\{huacongt,\,haoji\}@usc.edu} \qquad \url{https://massvid-project.github.io/MassVID-page/}}\\[-1.8em]
}

\begin{document}
\maketitle
{\renewcommand{\thefootnote}{\fnsymbol{footnote}}\footnotetext[2]{Corresponding author.}}

\begin{abstract}
Video large language models (Video-LLMs) turn every sampled frame into hundreds of visual tokens, which the language model must prefill before it answers, with an attention cost that grows quadratically with their number.
Training-free token compression reduces them to a fixed budget without touching any model weight.
Existing methods differ mainly in how they choose the tokens that represent the
rest, yet every delivered token still counts as one token in attention, so the language model cannot tell how much of the video each one stands for.
We start from a simple identity: $m$ tokens that share a key and value are attended exactly as one of them with its attention score raised by $\log m$, for any
query, including question tokens the compressor never sees.
On this identity we build MassVID, a training-free compressor in which every visual token is counted.
MassVID measures distances in the first-layer key/value space of the language model and splits the budget across frames with Curve-based Budget Allocation (CBA).
It quantizes each frame into groups, each delivered as one token at its centroid, and Mass-Preserving Delivery (MPD) adds the log of each group's size to its attention scores.
Experiments with Qwen2.5-VL-7B and Qwen3-VL-8B on four video benchmarks show that MassVID achieves the best average score at every retention ratio from 10\% to 25\%.
With only \textbf{10\%} of the visual tokens, MassVID preserves \textbf{97.6\%} and \textbf{97.5\%} of the vanilla model's performance on Qwen2.5-VL-7B and Qwen3-VL-8B, respectively.
\end{abstract}

\section{Introduction}
\label{sec:intro}

\begin{figure}[t]
  \centering
  \includegraphics[width=\linewidth]{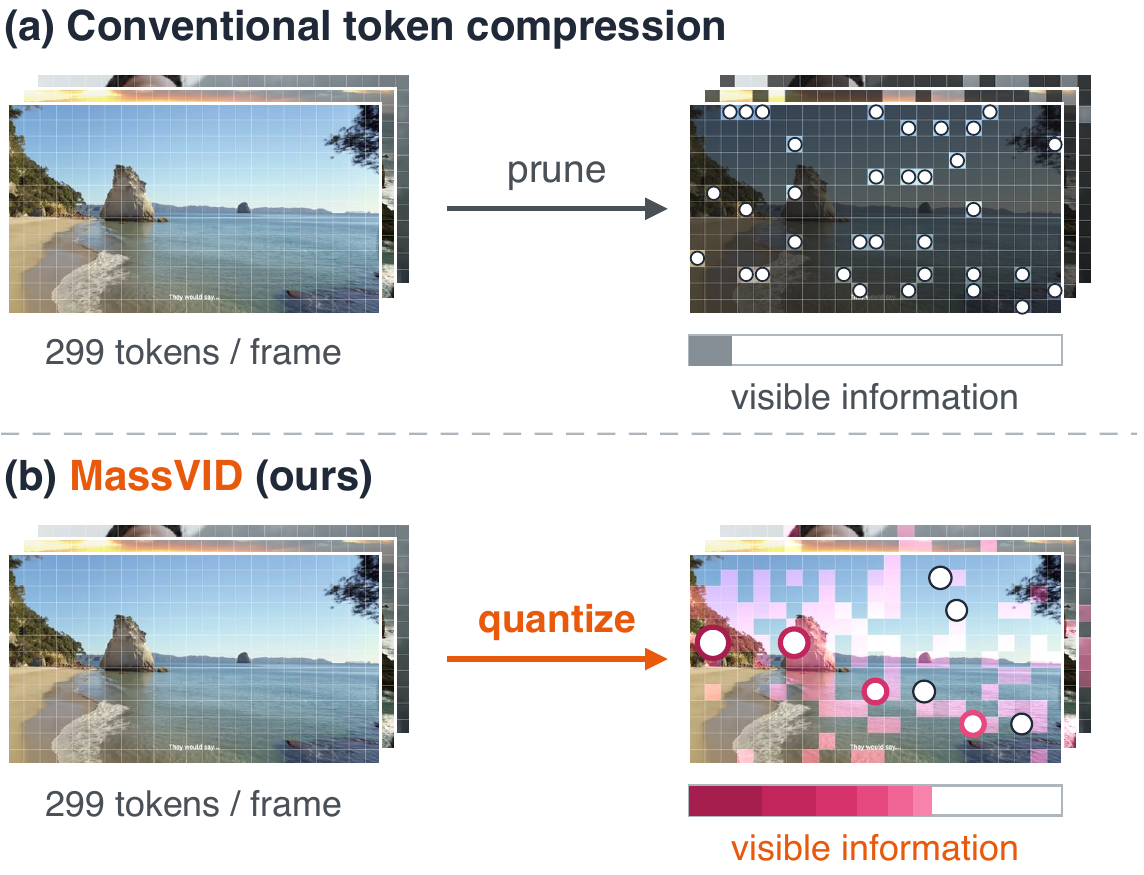}
  \caption{\textbf{Every token counts.} The same budget on one Video-MME
  frame (299 tokens, 34 delivered). (a)~Pruning delivers a subset of tokens, and each delivered token counts as one token in attention, however many tokens it replaces. (b)~MassVID assigns every token to a group and delivers one token per group together with its group size $m$, so that attention weights it as $m$ tokens. Ring size indicates $m$ for a few example groups.}
  \label{fig:teaser}
\end{figure}

Video large language models (Video-LLMs)~\citep{bai2025qwen2,li2024llavaov,zhang2024video}
can answer open-ended questions about what happens in a video, and they are
increasingly used in settings where a model must watch before it acts, such as
embodied agents~\citep{zhang2024navid,nvidia2025cosmosreason1}.
To read a video, a Video-LLM samples frames, turns each frame into
hundreds of visual tokens, and places them before
the question.
The visual input therefore grows with both the number of frames and the
resolution of each frame: 64 frames already amount to about
10{,}800 visual tokens in LLaVA-Video~\citep{zhang2024video}, while the question takes only a few dozen tokens.
The language model must prefill all of these tokens before it generates the first word of an answer, and the attention cost of prefill grows quadratically with the sequence length~\citep{vaswani2017attention}: doubling the frames
roughly quadruples it.
To keep this cost manageable, Video-LLMs usually run with few frames, at the risk of missing the moment that matters~\citep{fan2026flashvid}.

Visual token compression reduces this cost by passing only a fixed budget of visual tokens to the language model.
Training-free compressors leave the model weights unchanged, so the same compressor applies to any pretrained Video-LLM.
Recent training-free methods~\citep{yang2025visionzip,shen2025fastvid,fan2026flashvid,tao2025dycoke,huang2025prunevid}
retain most of the accuracy on video benchmarks with a small fraction of
the visual tokens.
They differ mainly in how they choose the tokens that represent the rest: by
attention scores~\citep{yang2025visionzip,shao2025holitom}, by similarity between tokens~\citep{fu2024framefusion,shao2025holitom}, or by the diversity of the kept set~\citep{alvar2025divprune,fang2026prunesid}.
Many of them further merge the remaining tokens into the kept ones~\citep{shen2025fastvid,fan2026flashvid,huang2025prunevid}.

These methods share one property: every token that enters the language model counts as one token.
A merged token that summarizes fifty background patches receives the same weight in attention as a single kept patch, so the language model can no longer tell how much of the video each delivered token accounts for (\cref{fig:teaser}a).
For example, five identical cars parked along a road produce nearly identical tokens; a compressor keeps one of them, which still tells what kind of car appears in the video, but no longer how many are parked there.
A better selection rule cannot fix this, because a compressor that runs before the language model must decide what to keep before the question is known. This is unavoidable when the same video is queried many times or watched by an agent before it acts.
Whether the count of cars matters depends on a question the compressor has not seen, and once a token is dropped or merged without its count, this decision cannot be undone.

This suggests a different goal: instead of guessing which tokens the question will need, a compressor should change the attention of the language model as little as possible for any query.
Our starting point is a simple identity. If $m$ tokens share the same key and value, every query attends to them exactly
as it attends to a single one of them whose attention score is raised by $\log m$.
Grouping tokens that are close in key/value space and delivering each group with its size therefore approximates the original attention without knowing the question; the approximation is exact for identical tokens and its error grows with the spread of each group.

Building on this identity, we propose MassVID, a training-free compressor that treats compression as vector quantization of the visual tokens rather than selection of a subset.
MassVID works in four steps.
First, it lifts every visual token to its key and value in the first decoder layer and measures all distances there, where the language model reads the tokens.
Second, a Curve-based Budget Allocation (CBA) module obtains the quantization cost of each frame at every budget from a single farthest-point pass, then splits the total budget so that the marginal cost is leveled across frames.
Third, each frame is quantized: every token joins its nearest seed, and each group is delivered as one token at its centroid (\cref{fig:teaser}b).
Fourth, a Mass-Preserving Delivery (MPD) module adds $\log m$ to the attention scores of each delivered token, where $m$ is its group size, and a second-order correction for the spread of the group's keys. Attention then reads each delivered token approximately as the group it stands for.
Proportional attention in ToMe~\citep{bolya2023tome} uses group sizes inside the vision encoder; MPD instead carries them into the causal attention of the language model at every layer, in both prefill and decoding, where delivered tokens are read by question tokens the compressor never sees.

We evaluate MassVID with Qwen2.5-VL-7B~\citep{bai2025qwen2} and Qwen3-VL-8B~\citep{bai2025qwen3} at 32 frames on four video benchmarks (Video-MME~\citep{fu2025video}, EgoSchema~\citep{mangalam2023egoschema}, LongVideoBench~\citep{wu2024longvideobench}, and MVBench~\citep{li2024mvbench}), and compare with state-of-the-art training-free compressors at the same retention ratio $R\in\{25\%,20\%,15\%,10\%\}$, following the setting of FlashVID~\citep{fan2026flashvid}.
MassVID achieves the best average score at every retention ratio on both backbones, preserving 99.7\% of the vanilla model's performance at $R=25\%$ and 97.6\% at $R=10\%$ on Qwen2.5-VL, and 99.4\% and 97.5\% on Qwen3-VL (\cref{tab:published}).
Our contributions are as follows:
\begin{itemize}
  \item We observe that most training-free compressors lose the multiplicity of the tokens they replace, and we formulate compression as quantization with mass preservation: grouping tokens in key/value space and delivering each group with its size approximates the original attention.
    \item We propose MassVID, which groups tokens in the first-layer key/value space of the language model, allocates the budget across frames by leveling marginal quantization cost (CBA), and carries group sizes and a second-order correction into the attention of the language model (MPD).
  \item Experiments on four video benchmarks and two backbones show that MassVID surpasses prior training-free compressors in average score at every retention ratio.
\end{itemize}

\section{Related Work}
\label{sec:related}

\begin{figure*}[t]
  \centering
  \includegraphics[width=\linewidth]{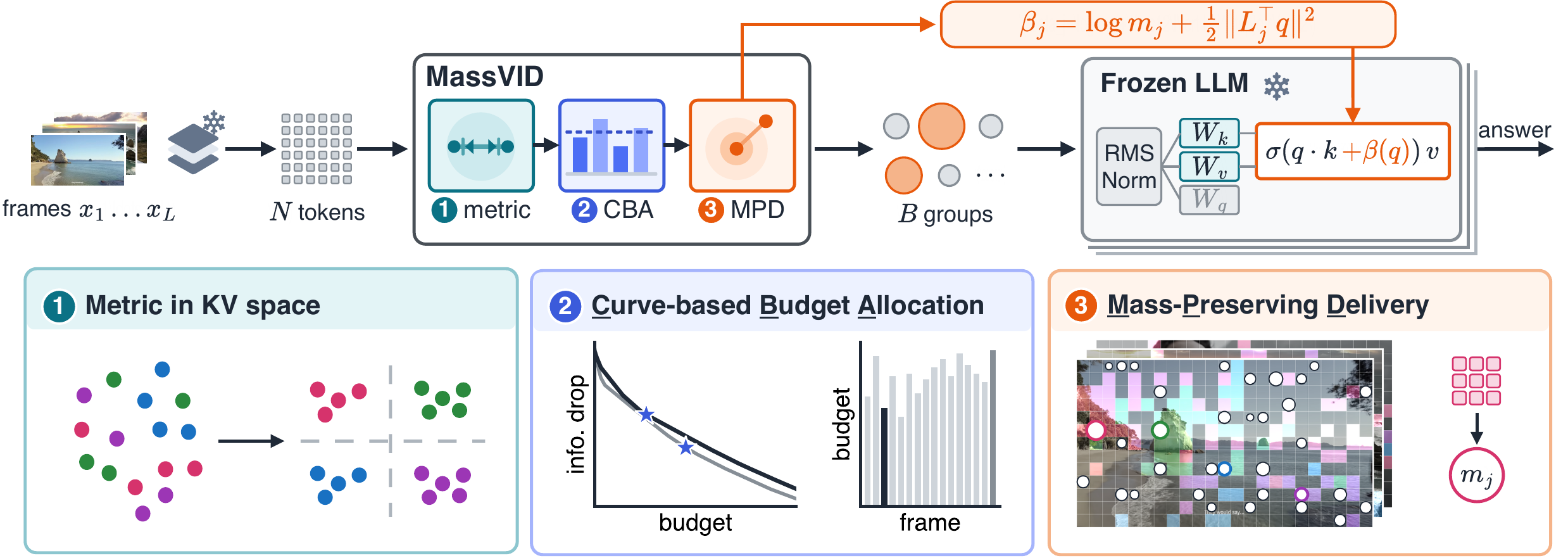}
  \caption{\textbf{MassVID.} Top: a frozen vision encoder turns the frames
  into $N$ tokens; before the frozen LLM, MassVID measures
  distances in the LLM's first-layer key/value space (\ding{172}~metric,
  \cref{sec:method_metric}), splits the budget across frames
  (\ding{173}~CBA, \cref{sec:method_cba}) and quantizes each frame into
  $b_t$ groups, $B=\sum_t b_t\ll N$ in all (\cref{sec:method_quant};
  circle size shows the group size $m_j$, schematic); each delivered
  token adds the bias $\beta_j=\log m_j+\tfrac12\lVert L_j^{\top}q\rVert^2$ to its
  attention scores in every layer (\ding{174}~MPD, \cref{sec:method_mpd}).
  Bottom: the three steps (\ding{172} schematic; \ding{173}--\ding{174} one
  Video-MME video). \ding{173}~left: information drop of two frames against
  their budget, a star at the budget each frame receives; right: the budget
  of every frame. \ding{174}~right: the $m_j$ tokens of one group become one
  delivered token.}
  \label{fig:framework}
\end{figure*}

Visual token compression reduces the visual tokens that a Video-LLM~\citep{bai2025qwen2,li2024llavaov,zhang2024video} passes to the language model.
Training-based approaches learn a compact resampler~\citep{li2023blip} or fine-tune the model around a compression pipeline~\citep{shen2024longvu}, and require retraining for each backbone;
we focus on training-free compression, which leaves the weights unchanged and transfers to any pretrained backbone.

\noindent\textbf{Token reduction in image LLMs.}
Training-free token reduction was mostly developed for single images.
ToMe merges similar tokens inside the vision transformer with bipartite matching, and carries the merged sizes through the encoder's attention as proportional attention~\citep{bolya2023tome}.
FastV prunes visual tokens with low attention after an early layer of the language model~\citep{chen2024image}.
VisionZip keeps a set of dominant tokens at the encoder output and condenses the remainder into a few contextual tokens~\citep{yang2025visionzip}. 
SparseVLM and PyramidDrop (ViCo) drop visual tokens progressively across layers of the language model~\citep{zhang2024sparsevlm,xing2024pyramiddrop}, DivPrune keeps a maximally diverse subset~\citep{alvar2025divprune}, and LLaVA-PruMerge selects tokens by \texttt{[CLS]} attention and merges the pruned ones back into the kept ones by key similarity~\citep{shang2024llava}.

\noindent\textbf{Token compression in Video-LLMs.}
Video makes compression more pressing: tokens multiply with the frame count, and much of the content repeats across frames.
DyCoke removes tokens that repeat across adjacent frames~\citep{tao2025dycoke}, and PruneVid separates static from dynamic tokens and merges the static ones over time~\citep{huang2025prunevid}.
STTM merges over a quadtree of spatial granularities, then across time~\citep{hyun2025multi}.
FrameFusion merges similar tokens and prunes unimportant ones inside the language model~\citep{fu2024framefusion}, and HoliTom combines global temporal segmentation with merging both before and inside the language model~\citep{shao2025holitom}.
PruneSID replaces attention scores with principal-component contributions~\citep{fang2026prunesid}, and InfoMerge estimates redundancy from segment-level temporal fingerprints and spectral statistics~\citep{liu2026infomerge}.
GSTEP selects tokens from the whole video by farthest-point sampling weighted by spatial and temporal density~\citep{zhang2026gstep}, \mbox{V-CAST} splits the budget across frames by the curvature of the frame-feature trajectory and keeps the most distinctive tokens of each frame~\citep{lin2026vcast}, and ForestPrune links similar tokens across frames into trees and prunes the leaves of the deepest trees~\citep{ju2026forestprune}.
\mbox{LLaVA-Scissor} merges the connected components of a thresholded similarity graph, first within and then across frames~\citep{sun2025llava}, and SimpleCluster clusters the tokens of all frames into as many clusters as the budget and keeps each cluster's mean~\citep{zhang2026rethinking}.
Some methods use the text query to guide reduction~\citep{zhang2024sparsevlm,han2024free,luo2025quota,liu2025kvtp};
MassVID is query-agnostic, so one compressed video can serve any number of questions.

\noindent\textbf{Clustering and KV-cache compression.}
Grouping tokens by clustering has been used in training-based Video-LLMs, such as the density-peak clustering of Chat-UniVi~\citep{jin2024chat}, where each cluster is averaged into one token without its size.
In text LLMs, KV-cache compression evicts or merges cached keys and values to reduce memory during decoding~\citep{zhang2023h2o,zhang2024cam,wan2024d2o};
these methods act on the cache after prefill, whereas MassVID compresses visual tokens before prefill and preserves group sizes in attention.

\noindent\textbf{Closest methods.}
FastVID~\citep{shen2025fastvid} segments the video by frame similarity and, within each segment, keeps tokens by \texttt{[CLS]} attention and visual density and merges the rest into anchor tokens; FlashVID~\citep{fan2026flashvid} combines attention- and diversity-based selection with tree-based spatiotemporal merging.
Both measure how close two tokens are by cosine similarity over the visual features that leave the vision encoder and projector, and every kept or merged token enters the attention of the language model with the weight of one token.
The other video methods above make the same two choices, including the clustering methods, whose cluster means also enter as single tokens~\citep{sun2025llava,zhang2026rethinking}.
Their similarities are taken over encoder or projector features or, for the methods that merge inside the language model, over the hidden states entering a decoder layer~\citep{fu2024framefusion,shao2025holitom}.
MassVID changes both.
It measures distances in the first-layer key/value space of the language model, where attention reads the tokens, and each delivered token carries the size of its group into attention.
ERA~\citep{wang2026era} also adds a log bias to the attention scores of merged visual tokens in the language model.
Its bias is a saliency-weighted count bounded by the cluster size and the same for every query, and its clusters are formed over vision-encoder features; even for identical tokens, the bias is generally below $\log m$.
MPD adds $\log m$, exact for identical keys, and a query-dependent second-order term for each group's key spread.
As this group-size bias does not depend on how representatives are chosen, it can be added to any of the selection rules above.

\section{Method}
\label{sec:method}

\subsection{Preliminaries}
\label{sec:method_prelim}

\noindent\textbf{Visual tokens and budget.}
A video is sampled to $L$ frames; the vision encoder and projector turn
frame $t$ into $N_f$ tokens. Both backbones merge two consecutive
frames into one temporal patch, our frame; 32 sampled frames give
$L=16$:
\begin{equation}
  X_t=\bigl(x_{t,1},\dots,x_{t,N_f}\bigr)\in\mathbb{R}^{N_f\times D},
  \label{eq:tokens}
\end{equation}
$N=L\,N_f$ tokens in all, with positions $\pi$ (frame time $\theta_t$, grid
coordinate $(h,w)$); we write $\mathcal{X}=(X_1,\dots,X_L)$ for the video. A
training-free compressor ${\mathcal{C}:(\mathcal{X},\pi,B)\mapsto(\tilde
X,\tilde\pi)}$ reduces them to $B<N$ tokens before the
language model, without changing weights; we report the budget as the
retention ratio $R=B/N$.

\noindent\textbf{Compression as a matrix.}
MassVID compresses each frame on its own (it is \emph{frame-closed}), so
frame $t$ is reduced by one
non-negative matrix,
\begin{equation}
  \tilde X_t=A_tX_t ,\qquad A_t\in\mathbb{R}_{\ge0}^{\,b_t\times N_f} ,
  \label{eq:alloc_matrix}
\end{equation}
with $\sum_t b_t=B$. In this form, pruning keeps a token through a one-hot
row and discards every token whose column is zero, and merging averages
several tokens in one row; neither records how many tokens a row stands for.
In MassVID every column has exactly one non-zero entry, so no token is discarded,
and row $j$ keeps its count $m_j$, its group size.

\noindent\textbf{Attention in the key/value space.}
The language model reads visual tokens only through attention. In its
first decoder layer a token $x$ becomes the key and value
${k=W_k\,\mathrm{RN}(x)}$ and ${v=W_v\,\mathrm{RN}(x)}$, with $\mathrm{RN}$ the
layer's input RMSNorm, and a query $q$ reads them as
\begin{equation}
  \mathrm{Attn}(q)
  =\frac{\sum_j w_j\,e^{q\cdot k_j}\,v_j}{\sum_j w_j\,e^{q\cdot k_j}} ,
  \label{eq:attn_measure}
\end{equation}
with $w_j=1$ in the uncompressed model. Two facts follow. First, attention
compares tokens through $k$ and $v$, not the projector outputs where
prior methods measure similarity; MassVID measures distances in this
key/value space (\cref{sec:method_metric}). Second, a token that stands for
$m$ tokens with one key should enter with weight $w=m$, i.e.\ the score
bias $\log m$, since $e^{q\cdot k+\log m}=m\,e^{q\cdot k}$;
when a group's keys differ, a second-order
term for their spread is added (\cref{sec:method_mpd}).

\subsection{Overview}
\label{sec:method_overview}

As shown in \cref{fig:framework} and \cref{alg:massvid}, MassVID lifts the
tokens to the first-layer key/value space and then compresses the video in
three stages, the first two sharing one farthest-point pass per frame.
\emph{Curve-based Budget Allocation} (CBA) measures the quantization cost of
every frame at every size and levels marginal cost across frames to fix the
per-frame token counts.
The quantization step groups each frame's tokens around its first $b_t$ seeds.
\emph{Mass-Preserving Delivery} (MPD) passes the group sizes into the language
model, so that attention reads each compressed token as the group it stands for.
Farthest-point sampling and centroid aggregation are themselves standard; what
the method contributes is the space the distances are measured in, the rule
that splits the budget, and the group-size bias.
The procedure is deterministic end to end, and inside the language model its
only change is one additive bias on visual attention scores.

\begin{algorithm}[t]
\small
\caption{MassVID Compression}
\label{alg:massvid}
\begin{algorithmic}[1]
\Require Visual tokens $\mathcal{X}\in\mathbb{R}^{L\times N_f\times D}$; positions $\pi$
\Require Budget $B$ with $L\le B<N$; per-frame cap $b_{\max}$
\Require Frozen first-layer RMSNorm, $W_k$, $W_v$; $\gamma_v{=}1$
\Ensure $B$ tokens $\tilde X$, masses $m$ ($\sum_j m_j{=}N$), positions $\tilde\pi$
\vspace{3pt}
\State $\mathcal{P} \gets \Phi(\mathcal{X})$ \Comment{\cref{eq:lift}}
\vspace{3pt}
\State \textbf{Stage 1: Curve-based Budget Allocation (CBA)}
\For{$t = 1$ to $L$}
    \State $\sigma_t \gets$ farthest-point order on $\mathcal{P}_t$
    \State $D_t(b),\, r_t(b)$ for $b \le \min(N_f, b_{\max})$ \Comment{\cref{eq:curves}}
    \State $\bar D_t \gets$ lower convex envelope of $D_t$
\EndFor
\State $b_t \gets 1$ for every frame $t$
\State frame $t$ is \emph{open} while $r_t(b_t)>0$ and $b_t<\min(N_f,b_{\max})$
\While{$\sum_t b_t < B$} \Comment{max-heap, \cref{eq:waterfill}}
    \State $t^\star \gets \operatorname{arg\,max}_{t\ \mathrm{open}}\, \bar D_t(b_t) - \bar D_t(b_t{+}1)$
    \State $b_{t^\star} \gets b_{t^\star} + 1$
\EndWhile
\vspace{3pt}
\State \textbf{Stage 2: Quantization}
\For{$t = 1$ to $L$}
    \For{each token $i$ of frame $t$}
        \State $a_t(i) \gets \operatorname{arg\,min}_{j\le b_t}\, d_\kappa(x_{t,i}, x_{t,\sigma_t(j)})$
    \EndFor
    \For{$j = 1$ to $b_t$}
        \State $m_{t,j} \gets |\{i : a_t(i) = j\}|$
        \State $\tilde x_{t,j} \gets \ell_{t,j}\, \bar y_{t,j} / \lVert \bar y_{t,j} \rVert$
               \Comment{\cref{eq:delivery}}
        \State $\tilde\pi_{t,j} \gets \pi(t, \sigma_t(j))$ \Comment{seed's position}
    \EndFor
\EndFor
\State $(\tilde X, m, \tilde\pi) \gets$ all groups, sorted by $\tilde\pi$
\vspace{3pt}
\State \textbf{Stage 3: Mass-Preserving Delivery (MPD)}
\State Add $\beta_j(q)$ to attention scores, all layers \Comment{\cref{eq:quadbias}}
\State \Return $(\tilde X, m, \tilde\pi)$
\end{algorithmic}
\end{algorithm}

\subsection{Key/Value Metric}
\label{sec:method_metric}

Every decision below compares tokens where the language model reads them: we
lift each token once to its first-layer key and value (\cref{sec:method_prelim})
and measure all distances in this lifted key/value space:
\begin{equation}
  \begin{aligned}
  \Phi(x)&=\bigl(W_k\,\mathrm{RN}(x),\ \sqrt{\gamma_v}\,W_v\,\mathrm{RN}(x)\bigr),\\
  d_\kappa(x,x')&=\bigl\lVert \Phi(x)-\Phi(x')\bigr\rVert_2 ,
  \end{aligned}
  \label{eq:lift}
\end{equation}
with $\gamma_v\ge1$ weighting the value half against the key half
($\gamma_v=1$ throughout), the range the bounds of \cref{app:theory} assume.
$\mathrm{RN}$ belongs inside $\Phi$: the key the language model forms is
$W_k\,\mathrm{RN}(x)$, never $W_k x$, and the two differ by a per-token radial
scale that the norm-free variant would read as content.
The lift is one matrix multiplication, and the lifted coordinates are discarded once the grouping
is fixed; every delivered token is built in the original space
(\cref{sec:method_quant}).

\subsection{Curve-based Budget Allocation}
\label{sec:method_cba}

\noindent\textbf{Measure each frame's cost curve.}
For frame $t$, farthest-point sampling~\citep{gonzalez1985clustering} in $d_\kappa$ produces a seed sequence
$\sigma_t$, in which $\sigma_t(1)$ is the token farthest from the frame's mean
and each next seed is the token farthest from those already chosen. The seed
sets are nested, so one pass yields the frame's cost at \emph{every} size at
once:
\begin{equation}
  \begin{aligned}
  D_t(b)&=\sum_i \min_{r\le b} d_\kappa\bigl(x_{t,i},x_{t,\sigma_t(r)}\bigr),\\
  r_t(b)&=\max_i \min_{r\le b} d_\kappa\bigl(x_{t,i},x_{t,\sigma_t(r)}\bigr),
  \end{aligned}
  \label{eq:curves}
\end{equation}
the total and the largest distance from the frame's tokens to their nearest of
$b$ seeds. $D_t$ is non-increasing in $b$, and it is the seed-assignment cost
of the quantizer of \cref{sec:method_quant}, not an estimate of it, because
both use the same seed sequence; the delivered centroids cost at most $2D_t$
(\cref{lem:centroid_cost}, \cref{app:theory}). We write $\bar D_t$ for its lower
convex envelope.

\noindent\textbf{Level marginal cost across frames.}
Given the $L$ curves, the budget is split by
\begin{equation}
  \begin{aligned}
  b^{*}&=\operatorname*{arg\,min}_{b\in\Delta_B}\ \sum_t \bar D_t(b_t),\\
  \Delta_B&=\bigl\{b\in\mathbb{N}^{L}:{\textstyle\sum_t} b_t=B,\\
  &\hphantom{{}=\bigl\{b\in\mathbb{N}^{L}:{}}1\le b_t\le\min(N_f,b_{\max})\bigr\},
  \end{aligned}
  \label{eq:waterfill}
\end{equation}
a reverse water-filling: at the optimum the marginal costs are leveled across
frames, and a frame whose curve has flattened stays at the floor. Because each
$\bar D_t$ is convex, the exact argmin is reached greedily, one token at a
time to the frame with the largest marginal drop
(\cref{lem:greedy}, \cref{app:derivations}), at $O(B\log L)$ with a
max-heap. A frame whose covering radius $r_t$ reaches zero or whose $b_t$
reaches its cap leaves the allocation, and the remaining tokens go to the
other frames; this never stalls while $B$ is at most the number of distinct
tokens the frames can supply (\cref{eq:th_distinct}). The envelope makes the allocation optimistic, $\sum_t
D_t(b_t)\ge\sum_t\bar D_t(b_t)$, with equality wherever $D_t$ is convex.

\subsection{Quantization}
\label{sec:method_quant}

CBA fixes how many tokens each frame keeps, but not what a kept token means.
Frame $t$ keeps the first $b_t$ seeds of the pass already run for
\cref{eq:curves}; each token joins its nearest seed, and each group is
delivered as a single token:
\begin{equation}
  \begin{aligned}
  a_t(i)&=\operatorname*{arg\,min}_{j\le b_t}
    d_\kappa\bigl(x_{t,i},x_{t,\sigma_t(j)}\bigr),\\
  \tilde x_{t,j}&=\ell_{t,j}\,\frac{\bar y_{t,j}}{\lVert\bar y_{t,j}\rVert},
  \qquad
  m_{t,j}=\bigl|\{i: a_t(i)=j\}\bigr| ,
  \end{aligned}
  \label{eq:delivery}
\end{equation}
where $\bar y_{t,j}$ is the mean of the group's tokens rescaled to a common
norm, $s(x_{t,i})\,x_{t,i}$ with
$s(x)=\sqrt{D}/\lVert x\rVert$, and $\ell_{t,j}$ the group's mean token norm.
This delivery rule is what the metric forces: the language model is guaranteed to
read $\tilde x_{t,j}$ as the metric-space centroid of its group, in direction
exactly and in magnitude up to one scalar $c_{t,j}\ge1$ per group, which
RMSNorm imposes and no rescaling of $\bar y_{t,j}$ removes
(\cref{lem:commute}, \cref{app:derivations});
delivering it at the mean token norm keeps a group of one exactly equal to its
token.
The delivered position is the seed's $(\theta_t,h,w)$, never an
average of coordinates, which in general is not a position
any token occupies. No token is
discarded, and $\sum_j m_j=N$.

\subsection{Mass-Preserving Delivery}
\label{sec:method_mpd}

The counts $m$ enter the language model as an additive bias on every visual
key's attention score,
\begin{equation}
  {\textstyle\sum_j}\mathrm{softmax}_j\bigl(q\cdot k_j+\log m_j\bigr)\,v_j
  =\frac{\sum_j m_j\,e^{q\cdot k_j}\,v_j}{\sum_j m_j\,e^{q\cdot k_j}},
  \label{eq:massbias}
\end{equation}
identical to reading the weighted measure of
\cref{eq:attn_measure}, holding per query, head and layer
(\cref{lem:mass}, \cref{app:derivations}).
In practice it is one broadcast add to the attention mask at every
decoder layer, in prefill and decoding.
Setting $m\equiv1$ gives a merge that drops the group sizes, this
module's ablation.

\noindent\textbf{Second-order term.}
\cref{eq:massbias} is exact when the members of a group share one key. When
they do not, the group's exact contribution to the softmax is
\begin{equation}
  \begin{aligned}
  &\sum_{i:\,a(i)=j} e^{q\cdot k_i}
  = m_j\,e^{q\cdot\bar k_j}\cdot
  \frac{1}{m_j}\sum_{i:\,a(i)=j} e^{q\cdot(k_i-\bar k_j)} ,
  \end{aligned}
  \label{eq:group_exact}
\end{equation}
with $\bar k_j$ the mean key of group $j$. The deviations sum to zero, so the
first-order term of the last factor vanishes, and to second order its
logarithm is $\tfrac12\,q^{\top}\Sigma_j q$, where $\Sigma_j$ is the
covariance of the group's keys (\cref{lem:cumulant}, \cref{app:theory}).
MPD therefore delivers the bias
\begin{equation}
  \beta_j(q)=\log m_j+\tfrac12\bigl\lVert L_j^{\top}q\bigr\rVert^{2},
  \label{eq:quadbias}
\end{equation}
where $L_jL_j^{\top}$ is a low-rank approximation of $\Sigma_j$, computed per
key head from the first-layer keys. It is evaluated at each position's first-layer
query $q$ and added unchanged at every layer, like $\log m$.
The rank is not fixed per group. The eigendirections of all groups are
ranked together by eigenvalue and the largest are kept until the mean rank
reaches $\bar n$, so a group whose members agree keeps none and reduces to
$\log m_j$.
Ranking by eigenvalue minimizes the expected bias error when the second moments
of the queries are isotropic (\cref{lem:lowrank}, \cref{app:theory}).

\definecolor{mygray}{gray}{.92}
\begin{table*}[t]
    \centering
    \setlength{\tabcolsep}{3pt}
    \renewcommand{\arraystretch}{1.2}
    \caption{\textbf{Comparison with training-free
    methods on the full benchmarks (32 frames).} Qwen2.5-VL baseline and
    vanilla numbers are quoted from \citet{fan2026flashvid}
    (their Tables~2 and~6), measured in LMMs-Eval~\citep{zhang2025lmms}
    with the same backbone, frame count and pixel bounds as ours. Qwen3-VL
    vanilla and FlashVID numbers are our runs of the released FlashVID code
    under the same protocol. $R$ is the retention ratio. }
    \label{tab:published}
    \resizebox{\linewidth}{!}{
        \begin{tabular}{l c c c c c c c c c c c}
            \toprule
            \multirow{2}{*}{\textbf{Method}} & \multirow{2}{*}{\makecell{\textbf{Retention} \\\textbf{Ratio} $R$}} & \multicolumn{4}{c}{\textbf{Video-MME}} & \multicolumn{2}{c}{\textbf{EgoSchema}} & \multirow{2}{*}{\makecell{\textbf{LongVideo}\\\textbf{Bench}}} & \multirow{2}{*}{\textbf{MVBench}} & \multicolumn{2}{c}{\textbf{Avg.}} \\
            \cmidrule(lr){3-6} \cmidrule(lr){7-8} \cmidrule(lr){11-12}
            &  & Short & Medium & Long & Overall & Subset & Total & & & Score & Rel.\ Acc (\%) \\
            \midrule
            \rowcolor{mygray}
            \multicolumn{12}{c}{\textit{Qwen2.5-VL-7B}} \\
            Vanilla & 100\% & 72.6 & 61.4 & 49.9 & 61.3 & 60.2 & 58.3 & 58.9 & 68.0 & 61.6 & 100.0 \\
            \hline
            VisionZip &  & 70.7 & 57.9 & \textbf{51.2} & 59.9 & 58.6 & 57.0 & 57.1 & \textbf{67.3} & 60.3 & 97.9 \\
            FastVID &  & 71.2 & 57.8 & 49.9 & 59.6 & 58.2 & 56.7 & 58.0 & 65.5 & 60.0 & 97.4 \\
            FlashVID &  & 71.1 & 58.7 & 49.1 & 59.6 & 59.4 & 57.2 & 58.1 & 67.1 & 60.5 & 98.2 \\
            MassVID & \multirow{-4}{*}{25\%} & \textbf{71.6} & \textbf{61.3} & 50.9 & \textbf{61.2} & \textbf{62.7} & \textbf{57.9} & \textbf{59.5} & 67.0 & \textbf{61.4} & \textbf{99.7} \\
            \hline
            VisionZip &  & 69.6 & 57.2 & \textbf{50.2} & 59.0 & 58.6 & 56.6 & 56.3 & 66.4 & 59.6 & 96.8 \\
            FastVID &  & 69.9 & 56.3 & 49.7 & 58.6 & 57.2 & 56.4 & 57.8 & 64.7 & 59.4 & 96.4 \\
            FlashVID &  & 70.4 & 58.6 & 49.7 & 59.6 & 59.2 & 56.8 & 58.1 & 66.5 & 60.2 & 97.7 \\
            MassVID & \multirow{-4}{*}{20\%} & \textbf{71.0} & \textbf{61.6} & 49.2 & \textbf{60.6} & \textbf{60.9} & \textbf{57.8} & \textbf{61.4} & \textbf{67.2} & \textbf{61.8} & \textbf{100.3} \\
            \hline
            VisionZip &  & 68.8 & 56.7 & 49.1 & 58.2 & 56.2 & 55.7 & 56.3 & 66.0 & 59.0 & 95.8 \\
            FastVID &  & 68.2 & 56.9 & 49.4 & 58.2 & 56.6 & 56.0 & 56.8 & 63.6 & 58.6 & 95.1 \\
            FlashVID &  & 69.8 & 57.1 & 49.3 & 58.7 & 57.6 & 56.4 & 56.8 & \textbf{66.6} & 59.6 & 96.8 \\
            MassVID & \multirow{-4}{*}{15\%} & \textbf{70.5} & \textbf{58.8} & \textbf{49.8} & \textbf{59.7} & \textbf{63.0} & \textbf{58.1} & \textbf{58.4} & 65.7 & \textbf{60.5} & \textbf{98.2} \\
            \hline
            VisionZip &  & 67.0 & \textbf{54.7} & 47.6 & 56.4 & 55.8 & 55.5 & 54.5 & 64.3 & 57.7 & 93.7 \\
            FastVID &  & 66.3 & 53.6 & 49.0 & 56.3 & 56.0 & 55.6 & 55.4 & 62.3 & 57.4 & 93.2 \\
            FlashVID &  & \textbf{68.1} & \textbf{54.7} & 49.0 & \textbf{57.3} & \textbf{57.4} & 55.9 & 57.1 & 65.5 & 58.9 & 95.6 \\
            MassVID & \multirow{-4}{*}{10\%} & 66.5 & 53.4 & \textbf{52.1} & \textbf{57.3} & 55.5 & \textbf{57.1} & \textbf{58.2} & \textbf{67.8} & \textbf{60.1} & \textbf{97.6} \\
            \midrule
            \rowcolor{mygray}
            \multicolumn{12}{c}{\textit{Qwen3-VL-8B}} \\
            Vanilla & 100\% & 76.8 & 62.4 & 55.4 & 64.9 & 67.6 & 65.7 & 60.1 & 67.4 & 64.5 & 100.0 \\
            \hline
            FlashVID &  & 73.9 & \textbf{60.9} & 53.7 & 62.8 & 66.4 & 64.8 & 58.1 & 66.9 & 63.1 & 97.8 \\
            MassVID & \multirow{-2}{*}{25\%} & \textbf{74.6} & 60.8 & \textbf{54.3} & \textbf{63.3} & \textbf{67.0} & \textbf{65.3} & \textbf{60.5} & \textbf{67.2} & \textbf{64.1} & \textbf{99.4} \\
            \hline
            FlashVID &  & \textbf{74.7} & \textbf{60.6} & \textbf{54.8} & \textbf{63.3} & 65.2 & 63.9 & 58.0 & 66.6 & 62.9 & 97.5 \\
            MassVID & \multirow{-2}{*}{20\%} & 74.2 & 60.5 & 54.1 & 63.0 & \textbf{66.4} & \textbf{64.8} & \textbf{60.2} & \textbf{66.8} & \textbf{63.7} & \textbf{98.8} \\
            \hline
            FlashVID &  & 72.2 & 60.1 & \textbf{54.7} & 62.3 & 64.4 & 63.3 & 57.7 & 65.7 & 62.2 & 96.4 \\
            MassVID & \multirow{-2}{*}{15\%} & \textbf{73.8} & \textbf{60.2} & 53.9 & \textbf{62.7} & \textbf{65.8} & \textbf{64.4} & \textbf{59.9} & \textbf{66.1} & \textbf{63.3} & \textbf{98.1} \\
            \hline
            FlashVID &  & 70.8 & 59.0 & 53.2 & 61.0 & 64.2 & 63.2 & 56.2 & 64.4 & 61.2 & 94.9 \\
            MassVID & \multirow{-2}{*}{10\%} & \textbf{73.4} & \textbf{59.9} & \textbf{53.7} & \textbf{62.4} & \textbf{65.3} & \textbf{64.0} & \textbf{59.6} & \textbf{65.4} & \textbf{62.9} & \textbf{97.5} \\
            \bottomrule
        \end{tabular}
    }
\end{table*}

\subsection{What is and is not guaranteed}
\label{sec:method_guarantee}

When each group is read through its mean key and value
with the bias $\log m$, the error of every first-layer attention read is
bounded by a constant times the average transport cost
$\frac1N\sum_t D_t(b_t)$ (\cref{thm:composition}\,(i), \cref{app:derivations}).
This is the objective the allocation minimizes, up to the envelope gap of
\cref{sec:method_cba}. The delivered tokens
add a radial-scale term (\cref{thm:composition}\,(ii), \cref{app:derivations}), and the second-order
bias has its own bound (\cref{thm:delivered}, \cref{app:theory}).
Propagation to task accuracy is measured, not proven. The bounds omit the
rotary position embedding (\cref{app:theory}) and do not cover the deployed
model.
Farthest-point sampling is a $2$-approximation for the covering radius
(\cref{lem:fps}, \cref{app:derivations}) but not for the summed cost, so the
allocation is optimal only for these seeds.

\section{Experiments}
\label{sec:experiments}

\begin{figure}[t]
  \centering
  \includegraphics[width=\linewidth]{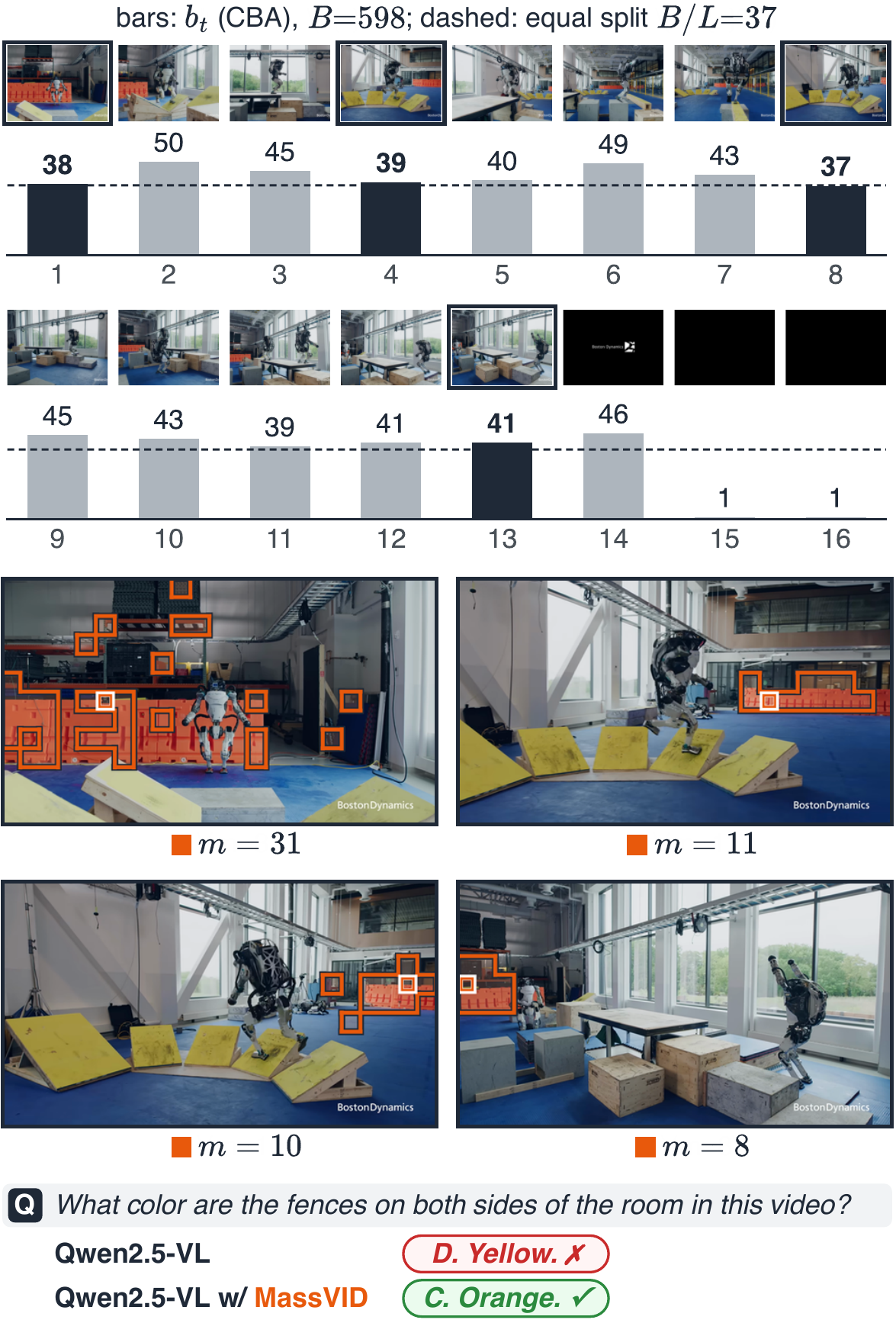}
  \caption{\textbf{Where the budget goes.} One Video-MME video at
  $R{=}10\%$: CBA's allotment $b_t$.
  Bottom: the four framed frames enlarged; in each, one group covering
  part of the orange fences is delivered as one token placed at the boxed
  patch, carrying the group size $m$.}
  \label{fig:qualitative}
\end{figure}

\subsection{Setup}
\label{sec:exp_setup}

\noindent\textbf{Benchmarks.}
We use the full sets under the protocol of
\citet{fan2026flashvid}: Video-MME~\citep{fu2025video} (2700), EgoSchema~\citep{mangalam2023egoschema} (5031; subset, 500), LongVideoBench validation~\citep{wu2024longvideobench} (1337) and MVBench~\citep{li2024mvbench} (3800, 19 tasks), 12{,}868
questions in all, each scored by multiple-choice accuracy.

\noindent\textbf{Backbone and anchors.}
Qwen2.5-VL-7B-Instruct~\citep{bai2025qwen2} at 32 frames with the published pixel bounds; the
uncompressed model under the same frames, pixels and kernel is the
\emph{vanilla} anchor.
We also evaluate Qwen3-VL-8B-Instruct~\citep{bai2025qwen3} at 32 frames under
the same protocol, with its own uncompressed run as the vanilla anchor.

\noindent\textbf{Implementation details.}
MassVID compresses only before the language model and keeps all $B$ delivered
tokens at every layer, with no pruning inside the language model. We set $B$
to $R$ times the number of visual tokens of the uncompressed video, so the
retention ratio is exactly $R$.
The distances are measured in the key/value space of the first decoder layer
with $\gamma_v=1$ (\cref{eq:lift}); CBA uses no per-frame cap
(${b_{\max}=N_f}$); the second-order term of MPD keeps a mean rank of
$\bar n=16$ per group (\cref{eq:quadbias}).
Unless otherwise specified, we use the same hyperparameters
for all benchmarks and retention ratios.
On Qwen2.5-VL, FlashVID and the other baselines are quoted from
\citet{fan2026flashvid} (\cref{tab:published}), measured with the same
backbone, frame count and pixel bounds. On Qwen3-VL, the vanilla model and
FlashVID are our runs of the released FlashVID code.
All our runs use NVIDIA A100 80G GPUs and
LMMs-Eval~\citep{zhang2025lmms} with greedy decoding. The language model runs under
SDPA, since the attention bias needs an attention mask; the vision
tower stays on FlashAttention-2~\citep{dao2024flashattention2}.

\subsection{Main results}
\label{sec:exp_main}

\begin{figure}[b]
  \centering
  \includegraphics[width=\linewidth]{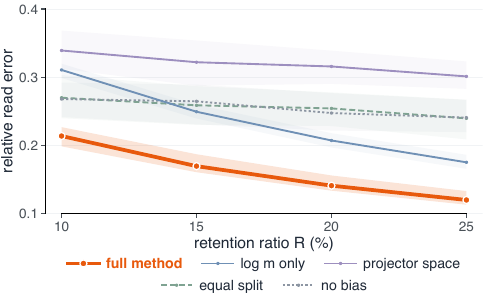}
  \caption{\textbf{Ablation read error.} Median relative first-layer read
  error of each variant of \cref{tab:ablation} on Video-MME videos.}
  \label{fig:ablation_vsR}
\end{figure}

\Cref{tab:published} compares MassVID with prior training-free methods. MassVID achieves the best average score at all retention ratios on both backbones, preserving 99.7\%, 100.3\%, 98.2\% and 97.6\% relative accuracy at $R=25\%$, 20\%, 15\% and 10\% on Qwen2.5-VL, and 99.4\%, 98.8\%, 98.1\% and 97.5\% at the same ratios on Qwen3-VL.

PruneVid~\citep{huang2025prunevid} and InfoMerge~\citep{liu2026infomerge} publish no
Qwen2.5-VL numbers and ERA~\citep{wang2026era} only image ones; they appear
in related work only.
\Cref{fig:qualitative} shows the allocation on one Video-MME
video at $R=10\%$, with one delivered token covering a run of fence
segments in each enlarged frame.

\subsection{Ablations}
\label{sec:exp_ablation}

We ablate the three modules of MassVID (the metric, the budget
allocation, and the delivery) on Video-MME with Qwen2.5-VL at $R=10\%$ and
$R=25\%$. Since the modules depend on each other, we start from the full
method and replace one module at a time with the conventional alternative
used by prior work, keeping the other two (\cref{tab:ablation}).
Per-video diagnostics, their definitions and a visualization of the
delivered groups are in \cref{app:ablation}.
\providecolor{mygray}{gray}{.92}
\begin{table*}[t]
    \centering
    \setlength{\tabcolsep}{4pt}
    \renewcommand{\arraystretch}{1.15}
    \caption{\textbf{Efficiency on Qwen2.5-VL-7B} (32 frames, one NVIDIA A100 80G, batch size 1, all rows under SDPA), averaged over 102 Video-MME videos with three timed runs each. Prefilling time and Time-To-First-Token (TTFT) are in ms. Avg.\ Score and Rel.\ Acc.\ are the averages of \cref{tab:published}.}
    \label{tab:efficiency}
    \resizebox{\linewidth}{!}{
        \begin{tabular}{l c c c c c c c c c}
            \toprule
            \multirow{2}{*}{\textbf{Method}} & \multirow{2}{*}{\makecell{\textbf{Retention}\\\textbf{Ratio} $R$}} & \multirow{2}{*}{\textbf{TFLOPs}} & \multirow{2}{*}{\makecell{\textbf{Vision}\\\textbf{Encoding}}} & \multicolumn{3}{c}{\textbf{Prefilling Time}} & \multirow{2}{*}{\textbf{TTFT}} & \multicolumn{2}{c}{\textbf{Avg.}} \\
            \cmidrule(lr){5-7} \cmidrule(lr){9-10}
            & & & & Compression & LLM Forward & Total & & Score & Rel. Acc (\%) \\
            \midrule
            \rowcolor{mygray}
            Vanilla & 100\% & 94.7 & 637.4 & -- & 810.1 & 810.1 (1.0$\times$) & 1454.5 (1.0$\times$) & 61.6 & 100.0 \\
            FlashVID & 10\% & 8.1 & 676.5 & 167.5 & 99.4 & 267.0 (3.0$\times$) & 951.3 (1.5$\times$) & 58.9 & 95.6 \\
            MassVID & 10\% & 8.1 & 677.0 & 213.2 & 92.2 & 305.4 (2.7$\times$) & 990.1 (1.5$\times$) & 60.1 & 97.6 \\
            \bottomrule
        \end{tabular}
    }
\end{table*}
\providecolor{mygray}{gray}{.92}
\begin{table}[t]
    \centering
    \setlength{\tabcolsep}{3pt}
    \renewcommand{\arraystretch}{1.2}
    \caption{\textbf{Module ablation by replacement} on Video-MME
    (Qwen2.5-VL-7B, 32 frames). Each row replaces one module of the full
    method with the conventional alternative and keeps the other two:
    \emph{Metric}, Euclidean distance in the projector output space;
    \emph{Allocation}, an equal split across frames; \emph{Delivery}, no
    attention bias, or the bias $\log m$ without the second-order term.}
    \label{tab:ablation}
    \resizebox{\linewidth}{!}{
        \begin{tabular}{l c c c c c}
            \toprule
            \textbf{Variant} & \textbf{$R$} & \textbf{Short} & \textbf{Medium} & \textbf{Long} & \textbf{Overall} \\
            \midrule
            Metric $\rightarrow$ projector space &  & 60.8 & 47.8 & 43.6 & 50.7 \\
            Allocation $\rightarrow$ equal split &  & 63.9 & 49.7 & 44.4 & 52.7 \\
            Delivery $\rightarrow$ no bias &  & 67.1 & 55.8 & 47.6 & 56.8 \\
            Delivery $\rightarrow$ $\log m$ only &  & \textbf{67.8} & \textbf{57.2} & 47.2 & \textbf{57.4} \\
            \rowcolor{mygray} MassVID (full) & \multirow{-5}{*}{10\%} & 66.5 & 53.4 & \textbf{52.1} & 57.3 \\
            \hline
            Metric $\rightarrow$ projector space &  & 59.9 & 50.2 & 43.2 & 51.1 \\
            Allocation $\rightarrow$ equal split &  & 65.6 & 50.2 & 43.4 & 53.1 \\
            Delivery $\rightarrow$ no bias &  & 70.6 & 58.1 & 50.6 & 59.7 \\
            Delivery $\rightarrow$ $\log m$ only &  & 70.1 & 58.9 & 50.4 & 59.8 \\
            \rowcolor{mygray} MassVID (full) & \multirow{-5}{*}{25\%} & \textbf{71.6} & \textbf{61.3} & \textbf{50.9} & \textbf{61.2} \\
            \bottomrule
        \end{tabular}
    }
\end{table}

\noindent\textbf{Ablation study on the metric.}
MassVID measures distances in the first-layer key/value space of the language model
(\cref{sec:method_metric}). Prior work compares tokens in the projector
output space; the replacement keeps our Euclidean distance but measures it
there. As shown in \cref{tab:ablation}, this lowers the overall score
from 57.3 to 50.7 at $R=10\%$ and from 61.2 to 51.1 at $R=25\%$,
the largest drop among the four replacements at both ratios.

\noindent\textbf{Ablation study on budget allocation.}
CBA splits the budget by leveling the frames' cost curves
(\cref{sec:method_cba}). In \cref{tab:ablation}, replacing CBA with
an equal split lowers the score from 57.3 to 52.7 at $R=10\%$
and from 61.2 to 53.1 at $R=25\%$.

\noindent\textbf{Ablation study on delivery.}
Each delivered token carries the attention bias of \cref{eq:quadbias}
(\cref{sec:method_mpd}). As shown in \cref{tab:ablation}, removing the bias,
as in merging methods that average a group without recording its size,
lowers the overall score from 57.3 to 56.8 at $R=10\%$ and from 61.2 to
59.7 at $R=25\%$.
Keeping $\log m$ and dropping the second-order term of
\cref{eq:quadbias} gives 57.4 at $R=10\%$, against 57.3 for the full
method, and lowers it from 61.2 to 59.8 at $R=25\%$.

Against each replacement, the full method has the lower relative
first-layer read error on all 102 videos (\cref{app:ablation}) and the
lowest median at every retention ratio (\cref{fig:ablation_vsR}).
Every replacement lowers the overall score at $R=25\%$, and
all but the $\log m$-only delivery lower it at \mbox{$R=10\%$}.

\subsection{Efficiency analysis}
\label{sec:exp_efficiency}

Token compression shortens the language model's input but itself takes
time. In \cref{tab:efficiency}, we measure the
inference cost on Qwen2.5-VL-7B on Video-MME videos. At $R=10\%$, MassVID reduces the language model's prefilling
cost from 94.7 to 8.1 TFLOPs; compression and the language model's forward pass
together take 305.4~ms instead of 810.1~ms, giving a 2.7$\times$ prefilling
speedup and a 1.5$\times$ TTFT speedup while preserving 97.6\% relative accuracy.

\section{Conclusion}
\label{sec:conclusion}

Training-free visual token compression decides what to keep before the
question is read, and in most methods every token it delivers counts as one
token in attention, however much of the video it stands for.
Yet $m$ tokens sharing a key and value are attended exactly as one token
whose attention score is raised by $\log m$.
MassVID uses this identity: it delivers every visual token through a group
and carries the group's size into attention.
It measures distances in the first-layer key/value space, uses CBA to split
the budget across frames, quantizes each frame into groups, and uses MPD to
add the log of each group's size to the attention scores.
It needs no training and delivers exactly the budget.
On four full benchmarks with Qwen2.5-VL-7B and Qwen3-VL-8B, MassVID achieves
the best average score at every retention ratio and preserves 97.6\% and
97.5\% of vanilla performance at $R=10\%$.

\noindent\textbf{Limitations and future work.}
Four limitations bound these claims.
First, on EgoSchema with Qwen2.5-VL the accuracy does not grow monotonically with the
budget: it peaks at $R=15\%$ on both the subset and the full set, and at
$R=10\%$ the subset falls by 7.5 points while the full set falls by 1.0.
Characterizing this non-monotonicity is future work.
Second, the attention-error bound of \cref{sec:method_guarantee} holds at
the first layer only; for later layers, only task accuracy is measured.
Third, MassVID is frame-closed: a group never crosses a frame boundary, so
redundancy between frames is reached only through the budget split.
Fourth, on Qwen2.5-VL the baselines of \cref{tab:published} are quoted from
\citet{fan2026flashvid}, while MassVID is our own run under SDPA.

\clearpage
{
    \small
    \bibliographystyle{ieeenat_fullname}
    \bibliography{bib/references}
}

\clearpage
\onecolumn
\begin{center}
  \Large
  \textbf{\thetitle}\\
  \vspace{0.5em}Supplementary Material
\end{center}
\addtocontents{toc}{\protect\setcounter{tocdepth}{2}}
\setcounter{tocdepth}{-1}
{\makeatletter\renewcommand{\numberline}[1]{#1\hskip 1em}\makeatother\tableofcontents}

\maketitlesupplementary
\appendix
\section{Theoretical Framework}
\label{app:theory}

This section derives the method in one chain, from the space in which the
first decoder layer reads visual tokens to the attention bias a delivered
token carries. It uses the notation of \cref{eq:tokens,eq:lift,eq:curves,eq:waterfill,eq:delivery}
and imports four short statements from \cref{app:derivations}:
\cref{lem:mass,lem:commute,lem:greedy,lem:fps}; it also refers to
\cref{thm:fidelity}, whose constant it uses, and to \cref{thm:composition},
whose bound it restates. All statements are made under
the following standing assumptions.
\begin{enumerate}
\item[(A1)] \emph{Position-free kernel.} A query $q$ scores a token with key
$k$ by $e^{q\cdot k}$, as in \cref{eq:attn_measure}, with $1/\sqrt{d_h}$
absorbed into the query. The rotary rotation of queries and keys is left out;
equivalently, all tokens that are compared sit at \mbox{one position}.
\item[(A2)] \emph{Linear projections.} Keys and values are linear in the
normalized token, and the numerical $\epsilon$ of RMSNorm is dropped.
Additive offsets are discussed at the points where they matter.
\item[(A3)] \emph{Bounded queries placed after the video.} The query attends
to all visual tokens and $\lVert q\rVert\le\rho$. The radius $\rho$ is a
parameter of the statements.
\end{enumerate}
Some statements need more and say so where they are made: \cref{lem:quant_read}
assumes $\gamma_v\ge1$, the groups of \cref{app:theory_quant} are formed
under \cref{eq:th_distinct}, \cref{thm:delivered} assumes non-empty groups
with $\bar y_j\neq0$, and \cref{lem:lowrank}(ii) assumes random queries with
a second moment. What they leave out is collected at the end.

\subsection{The key/value space}
\label{app:theory_kv}

\begin{definition}[key/value space]
\label{def:kv_space}
Let $\mathrm{RN}(x)=\sqrt{D}\,(g\odot x)/\lVert x\rVert$ be the input RMSNorm
of the first decoder layer with frozen gain $g$,
$\Gamma=\operatorname{diag}(g)$ and $\hat x=x/\lVert x\rVert$. Let $h$ range
over the $H_{\mathrm{kv}}$ key/value heads of the layer, with frozen
projections $W_k^{h},W_v^{h}\in\mathbb{R}^{d_h\times D}$; under grouped-query
attention each query head reads exactly one of them. The key and value of a
token $x\neq0$ in head $h$ are
\[
  k^{h}(x)=W_k^{h}\,\mathrm{RN}(x),\qquad
  v^{h}(x)=W_v^{h}\,\mathrm{RN}(x).
\]
The \emph{KV space} of head $h$ is $\mathbb{R}^{d_h}\times\mathbb{R}^{d_h}$,
the space of pairs $(k^{h},v^{h})$. The lift of \cref{eq:lift} stacks the
key/value heads, its $W_k$ and $W_v$ being the projections $W_k^{h}$ and
$W_v^{h}$ of all heads stacked row-wise,
$\Phi(x)=\bigl((k^{h}(x))_{h},\sqrt{\gamma_v}\,(v^{h}(x))_{h}\bigr)$, so that
for two tokens $x,x'$
\begin{equation}
  \begin{aligned}
  d_\kappa(x,x')^{2}
  &=\sum_{h}\bigl\lVert k^{h}(x)-k^{h}(x')\bigr\rVert^{2}\\
  &\quad+\gamma_v\sum_{h}\bigl\lVert v^{h}(x)-v^{h}(x')\bigr\rVert^{2}.
  \end{aligned}
  \label{eq:th_stack}
\end{equation}
\end{definition}

\noindent
Two facts follow from the definition. First, \cref{eq:th_stack} gives, for
every head, $\lVert k^{h}(x)-k^{h}(x')\rVert\le d_\kappa(x,x')$ and
$\sqrt{\gamma_v}\,\lVert v^{h}(x)-v^{h}(x')\rVert\le d_\kappa(x,x')$.
Second, since $\mathrm{RN}(x)=\sqrt{D}\,\Gamma\hat x$, keys and values are
bounded for every token by constants of the frozen weights,
\begin{equation}
  \begin{aligned}
  \lVert k^{h}(x)\rVert&\le K:=\sqrt{D}\,\max_h\lVert W_k^{h}\Gamma\rVert_{\mathrm{op}},\\
  \lVert v^{h}(x)\rVert&\le V:=\sqrt{D}\,\max_h\lVert W_v^{h}\Gamma\rVert_{\mathrm{op}} .
  \end{aligned}
  \label{eq:th_KV}
\end{equation}
These play the role of the $K$ and $V$ of \cref{thm:fidelity}. Let $h'$
range over the query heads of the layer, with frozen query projections
$W_q^{h'}\in\mathbb{R}^{d_h\times D}$. For a query formed by the first layer
from a token, the same computation, with the factor $1/\sqrt{d_h}$ absorbed
as in \textup{(A1)}, gives
$\lVert q\rVert\le\sqrt{D/d_h}\,\max_{h'}\lVert W_q^{h'}\Gamma\rVert_{\mathrm{op}}$,
so $\rho$ can be taken as a constant of the frozen weights as well. If the
projections carry offsets, key and value differences between
two tokens are unchanged and the bounds of \cref{eq:th_KV} grow by the offset
norms; the one place an offset does not cancel is the radial scale of
\cref{app:theory_compose}, treated there. We write the linear case.

A query $q$ attends to the $N$ visual tokens and to a finite set
$\mathcal{O}$ of other tokens (system and text), whose keys and values obey
\cref{eq:th_KV} as well. For non-negative weights $w$ on the visual tokens
define the context measure and its read
\begin{equation}
  \begin{aligned}
  \nu_w&=\sum_{o\in\mathcal{O}}\delta_{(k_o,v_o)}
        +\sum_{i}w_i\,\delta_{(k_i,v_i)},\\
  \mathrm{Attn}(q;\nu)&=
  \frac{\int e^{q\cdot k}\,v\;d\nu(k,v)}{\int e^{q\cdot k}\;d\nu(k,v)} ,
  \end{aligned}
  \label{eq:th_context}
\end{equation}
where $\delta_{(k,v)}$ is the unit point mass at $(k,v)$.
$\mathrm{Attn}(q;\nu)$ is unchanged when $\nu$ is multiplied by a positive
constant, so with $\mathcal{O}=\emptyset$ this is \cref{eq:attn_measure}.

\begin{lemma}[attention reads a measure]
\label{lem:reads_measure}
Under \textup{(A1)}, the output of a query head at query $q$ is
$\mathrm{Attn}(q;\nu_{\mathbf 1})$, with the keys and values of the key/value
head $h$ it reads. If each visual token carries a weight $w_i>0$, realized as
the additive score bias $\log w_i$ \textup{(\cref{lem:mass})}, the output is
$\mathrm{Attn}(q;\nu_w)$. Consequently, two weighted families of visual
tokens, of any lengths, that induce the same measure
$\sum_i w_i\,\delta_{(k^{h}_i,v^{h}_i)}$ on the KV space of head $h$ give the
same output for every $q$ and $\mathcal{O}$.
\end{lemma}
\begin{proof}
The head computes
$\sum_{j}w_je^{q\cdot k_j}v_j/\sum_{j}w_je^{q\cdot k_j}$ over the tokens $j$
it attends to, since $e^{q\cdot k_j+\log w_j}=w_je^{q\cdot k_j}$; numerator
and denominator are the integrals of $e^{q\cdot k}v$ and $e^{q\cdot k}$
against $\nu_w$. Both integrals depend on the visual tokens only through
$\sum_i w_i\,\delta_{(k_i,v_i)}$.
\end{proof}

\subsection{KV distances bound the read error}
\label{app:theory_bound}

\begin{lemma}[token replacement]
\label{lem:replace}
Fix a head and a query with $\lVert q\rVert\le\rho$. Let
$(k_j,v_j,w_j)_{j\in J}$ be a finite family with weights $w_j>0$ and
$\lVert v_j\rVert\le V$, and let
$p_j=w_je^{q\cdot k_j}/\sum_{l}w_le^{q\cdot k_l}$. For $i\in I\subseteq J$
replace $(k_i,v_i)$ by $(k_i',v_i')$ with $\lVert v_i'\rVert\le V$, keeping
the weights, and write $\Delta^{k}_i=\lVert k_i'-k_i\rVert$,
$\Delta^{v}_i=\lVert v_i'-v_i\rVert$. Then the read $F_0$ before and the read
$F_1$ after the replacement satisfy
\begin{equation}
  \lVert F_1-F_0\rVert\le
  e^{2\rho\max_{i\in I}\Delta^{k}_i}\sum_{i\in I}p_i\,
  \bigl(\Delta^{v}_i+2\rho V\,\Delta^{k}_i\bigr).
  \label{eq:th_replace}
\end{equation}
If in addition all keys, old and new, have norm at most $K$, then with
$Z=\sum_{j}w_j$
\begin{equation}
  \lVert F_1-F_0\rVert\le
  e^{2\rho K}\sum_{i\in I}\frac{w_i}{Z}\,
  \bigl(\Delta^{v}_i+2\rho V\,\Delta^{k}_i\bigr).
  \label{eq:th_replace_uniform}
\end{equation}
\end{lemma}
\begin{proof}
Interpolate: for $\theta\in[0,1]$ and $i\in I$ let
$k_i(\theta)=k_i+\theta(k_i'-k_i)$, $v_i(\theta)=v_i+\theta(v_i'-v_i)$, leave
the other tokens fixed, and let $p_j(\theta)$ and
$F(\theta)=\sum_jp_j(\theta)v_j(\theta)$ be the probabilities and the read at
$\theta$, so that $F(0)=F_0$ and $F(1)=F_1$. With
$\alpha_i=q\cdot(k_i'-k_i)$ for $i\in I$ and $\alpha_j=0$ otherwise,
$\frac{d}{d\theta}p_j=p_j\bigl(\alpha_j-\sum_lp_l\alpha_l\bigr)$, hence
\[
  \frac{dF}{d\theta}=\sum_{i\in I}p_i(\theta)\Bigl[(v_i'-v_i)
  +\alpha_i\bigl(v_i(\theta)-F(\theta)\bigr)\Bigr].
\]
Every $v_j(\theta)$ lies in the ball of radius $V$ and $F(\theta)$ is a
convex combination of them, so $\lVert v_i(\theta)-F(\theta)\rVert\le2V$;
also $\lvert\alpha_i\rvert\le\rho\,\Delta^{k}_i$. Therefore
$\lVert dF/d\theta\rVert\le\sum_{i\in I}p_i(\theta)
(\Delta^{v}_i+2\rho V\Delta^{k}_i)$.
Each score $q\cdot k_i(\theta)$, $i\in I$, moves by at most
$\theta\rho\Delta^{k}_i\le\rho\max_i\Delta^{k}_i$ and the other scores do not
move, so the numerator $w_ie^{q\cdot k_i(\theta)}$ of $p_i(\theta)$ is at
most $e^{\rho\max_i\Delta^{k}_i}$ times its value at $\theta=0$ and the
normalizer $\sum_lw_le^{q\cdot k_l(\theta)}$ is at least
$e^{-\rho\max_i\Delta^{k}_i}$ times its value at $\theta=0$; hence
$p_i(\theta)\le e^{2\rho\max_i\Delta^{k}_i}p_i$, and integrating over $\theta$
gives \cref{eq:th_replace}. If all keys have norm at most $K$, so do the
interpolated ones, and $p_i(\theta)\le e^{2\rho K}w_i/Z$ directly, which
gives \cref{eq:th_replace_uniform}.
\end{proof}
\noindent
\Cref{eq:th_replace_uniform} is linear in the key and value displacements and
involves nothing else about the tokens; \cref{eq:th_replace} carries the
additional factor $e^{2\rho\max_i\Delta^{k}_i}$. By the Cauchy--Schwarz
inequality in $\mathbb{R}^{2}$, applied to $(1,2\rho V)$ and
$(\Delta^{v}_i,\Delta^{k}_i)$,
\[
  \Delta^{v}_i+2\rho V\Delta^{k}_i\le\bigl(1+4\rho^{2}V^{2}\bigr)^{1/2}
  \bigl((\Delta^{k}_i)^{2}+(\Delta^{v}_i)^{2}\bigr)^{1/2},
\]
so, measured by the Euclidean distance of pairs $(k,v)$, the constant of
\cref{eq:th_replace_uniform} is
$C=e^{2\rho K}(1+4\rho^{2}V^{2})^{1/2}$, the constant of
\cref{thm:fidelity}; it is at most $e^{2\rho K}(1+2\rho V)$.

\noindent
\emph{Couplings.} The lemma is stated for a replacement token by token; the
same argument covers any coupling. Let $\mu=\sum_iw_i\,\delta_{z_i}$ and
$\tilde\mu=\sum_j\tilde w_j\,\delta_{z_j'}$ be finitely supported measures of
equal total mass $Z$ on pairs $z=(k,v)$ obeying \cref{eq:th_KV}, and let
$(\pi_{ij})$ be non-negative with $\sum_j\pi_{ij}=w_i$ and
$\sum_i\pi_{ij}=\tilde w_j$. The family indexed by the pairs $(i,j)$ with
$\pi_{ij}>0$, carrying the pair $z_i$ and the weight $\pi_{ij}$, induces
$\mu$; after replacing $z_i$ by $z_j'$ it induces $\tilde\mu$. By
\cref{lem:reads_measure} and \cref{eq:th_replace_uniform},
\[
  \bigl\lVert\mathrm{Attn}(q;\tilde\mu)-\mathrm{Attn}(q;\mu)\bigr\rVert
  \le C\sum_{i,j}\frac{\pi_{ij}}{Z}\,\lVert z_i-z_j'\rVert ,
\]
and the infimum over $\pi$ is $C$ times the $1$-Wasserstein distance of the
normalized measures. This is the statement of \cref{thm:fidelity} for
finitely supported measures. The chain below uses only the token-by-token
form.

\subsection{Feature space and KV space}
\label{app:theory_feature}

FastVID assigns tokens to anchors, and FlashVID links and diversifies tokens,
by cosine similarity over visual features computed before the language model~\citep{shen2025fastvid,fan2026flashvid}; FastVID additionally selects its
anchors with Euclidean distances on the same features. The next lemma states
how the cosine geometry of the tokens $x$ at the decoder input, that is, of
the directions $\hat x$, relates to $d_\kappa$.

\begin{lemma}[cosine similarity and $d_\kappa$]
\label{lem:cosine}
Let $M\in\mathbb{R}^{2H_{\mathrm{kv}}d_h\times D}$ stack the rows of
$W_k^{h}\Gamma$ and $\sqrt{\gamma_v}\,W_v^{h}\Gamma$ over the key/value
heads, and let $\chi_{\max}\ge\chi_{\min}\ge0$ be the square roots of the
largest and smallest eigenvalues of $M^{\top}M$, so that $\chi_{\min}=0$
whenever $2H_{\mathrm{kv}}d_h<D$. For tokens $x,x'$ let
$\ell(x,x')=\lVert\hat x-\hat x'\rVert=\sqrt{2-2\cos(x,x')}$. Then
\begin{equation}
  \begin{gathered}
  d_\kappa(x,x')=\sqrt{D}\,\bigl\lVert M(\hat x-\hat x')\bigr\rVert,\\
  \chi_{\min}\sqrt{D}\,\ell(x,x')\le d_\kappa(x,x')
  \le\chi_{\max}\sqrt{D}\,\ell(x,x') .
  \end{gathered}
  \label{eq:th_cosine}
\end{equation}
If $\chi_{\min}<\chi_{\max}$ and $D\ge3$, there are tokens $x,z,z'$ with
$\cos(x,z')>\cos(x,z)$ and $d_\kappa(x,z')>d_\kappa(x,z)$.
\end{lemma}
\begin{proof}
$\Phi(x)=\sqrt{D}\,M\hat x$ by \cref{def:kv_space}, and
$\lVert\hat x-\hat x'\rVert^{2}=2-2\cos(x,x')$, which gives
\cref{eq:th_cosine}. For the second claim let
$e_1,e_2$ be orthonormal eigenvectors of $M^{\top}M$ for $\chi_{\max}^{2}$
and $\chi_{\min}^{2}$, $e_3$ a unit vector orthogonal to both, and
$\vartheta\in(\chi_{\min}/\chi_{\max},1)$. Put
$\hat x=\tfrac{\vartheta}{2}e_1+\tfrac12e_2
+(\tfrac34-\tfrac{\vartheta^{2}}{4})^{1/2}e_3$,
$\hat z=\hat x-e_2$ and $\hat z'=\hat x-\vartheta e_1$. All three are unit
vectors,
$\cos(x,z)=\tfrac12<1-\tfrac{\vartheta^{2}}{2}=\cos(x,z')$, while
$d_\kappa(x,z)=\sqrt{D}\,\chi_{\min}<\sqrt{D}\,\vartheta\,\chi_{\max}
=d_\kappa(x,z')$.
\end{proof}
\noindent
Thus a cosine threshold bounds $d_\kappa$ only through $\chi_{\max}$, and
the nearest neighbor of a token under cosine similarity need not be its
nearest neighbor under $d_\kappa$; by \cref{lem:replace}, it is $d_\kappa$
that enters the read-error bound. The lemma shows that the
orderings can differ, not how often they do on real tokens.

\subsection{Quantization and allocation}
\label{app:theory_quant}

Let $G_{t,j}=\{i:a_t(i)=j\}$ be the groups of \cref{eq:delivery}, with sizes
$m_{t,j}$ and seeds $x_{t,\sigma_t(j)}$. Write $u_t=\min(N_f,b_{\max})$ for
the cap of frame $t$ and $n_t$ for the number of distinct lifts
$\Phi(x_{t,i})$ among the tokens of frame $t$. Throughout we assume
\begin{equation}
  B\le\sum_t\min(u_t,n_t),
  \label{eq:th_distinct}
\end{equation}
that is, the budget does not exceed the number of distinct lifted points the
frames can supply under their caps. Under \cref{eq:th_distinct} every group
is non-empty. We read the argmax of \cref{alg:massvid} as running over the
frames with $r_t(b_t)>0$ and $b_t<u_t$, as in \cref{app:derivations_alloc},
and show by induction on the rounds that the first $b_t$ seeds of every frame
have pairwise distinct lifts. This holds at the start, where every $b_t=1$.
In a round, $\sum_tb_t<B$, so by \cref{eq:th_distinct} some frame has
$b_t<\min(u_t,n_t)$. By the induction hypothesis its $b_t$ seeds have $b_t<n_t$
distinct lifts, so some token of the frame has a lift different from all of
them; since $d_\kappa(x,x')=\lVert\Phi(x)-\Phi(x')\rVert$, that token is at
positive distance from every seed, hence $r_t(b_t)>0$ and the set over which
the argmax runs is non-empty. The frame chosen has $r_t(b_t)>0$, and by the
farthest-point order the seed added to it attains $r_t(b_t)$: it is at
distance exactly $r_t(b_t)$ from its nearest earlier seed and at distance at
least $r_t(b_t)>0$ from every earlier seed of the frame, which is the
induction step. Consequently each seed is at distance zero from itself and at
positive distance from the other seeds of its frame, so it is assigned to its
own group and $m_{t,j}\ge1$. Without \cref{eq:th_distinct} this can fail: in
a round with $\sum_tb_t<B$ in which no frame has $r_t(b_t)>0$ and $b_t<u_t$,
the completion of the algorithm in \cref{app:derivations_alloc} raises a
frame with $r_t(b_t)=0$, the new seed then has the same lift as an earlier
seed, and with smallest-index tie-breaking in the assignment its group is
empty, so $\log m$ and the group means are undefined for it. Let $\bar k_{t,j}$,
$\bar v_{t,j}$, $\bar\Phi_{t,j}$ be the means of the keys, the values and the
lifts over $G_{t,j}$. $D_t$ and $r_t$ are the cost curve and the covering
radius of \cref{eq:curves}, $\bar D_t$ the lower convex envelope of $D_t$,
and $\Delta_B$ the set of feasible splits of \cref{eq:waterfill}.

\begin{lemma}[centroid cost against seed cost]
\label{lem:centroid_cost}
For every group,
\[
  \sum_{i\in G_{t,j}}\bigl\lVert\Phi(x_{t,i})-\bar\Phi_{t,j}\bigr\rVert
  \le2\sum_{i\in G_{t,j}}d_\kappa\bigl(x_{t,i},x_{t,\sigma_t(j)}\bigr),
\]
and summed over frame $t$ the right-hand side is $2D_t(b_t)$.
\end{lemma}
\begin{proof}
Write $\Phi_i$ for $\Phi(x_{t,i})$, $\Phi_\circ$ for the seed's lift and $m$
for the group size. Then
$\lVert\Phi_i-\bar\Phi\rVert\le\lVert\Phi_i-\Phi_\circ\rVert
+\lVert\Phi_\circ-\bar\Phi\rVert$ and
$\lVert\Phi_\circ-\bar\Phi\rVert\le\frac1m\sum_{l}\lVert\Phi_\circ-\Phi_l\rVert$;
summing over the $m$ members gives the factor two. The second claim follows
from \cref{eq:curves}, as every token goes to its nearest seed.
\end{proof}

\begin{lemma}[quantization error in the read]
\label{lem:quant_read}
Let $\gamma_v\ge1$ and $\lVert q\rVert\le\rho$, and let $\bar\nu$ be the
context measure in which the visual part of $\nu_{\mathbf 1}$ is replaced by
$\sum_{t,j}m_{t,j}\,\delta_{(\bar k_{t,j},\bar v_{t,j})}$. Then, with
$C=e^{2\rho K}(1+4\rho^{2}V^{2})^{1/2}$ the constant of \cref{thm:fidelity},
\begin{equation}
  \begin{aligned}
  &\bigl\lVert\mathrm{Attn}(q;\bar\nu)-\mathrm{Attn}(q;\nu_{\mathbf 1})\bigr\rVert\\
  &\quad\le\frac{C}{N}\sum_{t,j}\sum_{i\in G_{t,j}}
     \bigl\lVert\Phi(x_{t,i})-\bar\Phi_{t,j}\bigr\rVert\\
  &\quad\le\frac{2C}{N}\sum_t D_t(b_t).
  \end{aligned}
  \label{eq:th_quant}
\end{equation}
\end{lemma}
\begin{proof}
Replace every visual pair $(k_{t,i},v_{t,i})$ by the centroid pair of its
group, with unit weights. By \cref{lem:reads_measure} the result reads
$\bar\nu$. The centroids are means of keys and values, so they obey
\cref{eq:th_KV}, and \cref{eq:th_replace_uniform} applies with
$Z=N+\lvert\mathcal{O}\rvert\ge N$. The centroid pair of the head is the
head's block of $\bar\Phi_{t,j}$ (with the value part unscaled), so by
\cref{eq:th_stack} and $\gamma_v\ge1$,
$(\Delta^{k}_i)^{2}+(\Delta^{v}_i)^{2}\le
\lVert\Phi(x_{t,i})-\bar\Phi_{t,j}\rVert^{2}$. The Cauchy--Schwarz bound
after \cref{lem:replace} then gives
$e^{2\rho K}(\Delta^{v}_i+2\rho V\Delta^{k}_i)\le
C\lVert\Phi(x_{t,i})-\bar\Phi_{t,j}\rVert$, which is the first inequality,
and \cref{lem:centroid_cost} gives the second.
\end{proof}
\noindent
A token with key $\bar k_{t,j}$, value $\bar v_{t,j}$ and the mass bias
$\log m_{t,j}$ is read as the weighted measure $\bar\nu$ exactly
(\cref{lem:mass,lem:reads_measure}), so \cref{eq:th_quant} bounds the error
of mass-only delivery at the group centroids. Its first inequality has the
constant $C$ with the cost measured to the centroid, which is the form in
which \cref{thm:composition} is written; expressing the cost by the
seed costs $D_t$, which are what the allocation sees, costs the factor two.
\Cref{eq:th_quant} does not contain the radial scale $c_j$ of the delivered
token; that term is in \cref{thm:delivered}. The right-hand side depends on
the split only through $\sum_tD_t(b_t)$. The allocation of
\cref{eq:waterfill} minimizes the lower envelope
$\sum_t\bar D_t(b_t)\le\sum_tD_t(b_t)$ exactly over $\Delta_B$
(\cref{lem:greedy}), not the sum itself. The covering radius $r_t(b_t)$ of
the farthest-point seeds is at most twice the optimal $b_t$-center radius of
the frame (\cref{lem:fps}); this comparison is not used below. Every token is
assigned to its nearest seed, so a member $x_{t,l}$ of $G_{t,j}$ satisfies
$\lVert\Phi(x_{t,l})-\Phi_\circ\rVert\le r_t(b_t)$, where $\Phi_\circ$ is the
seed's lift. Averaging over the group,
$\lVert\Phi_\circ-\bar\Phi_{t,j}\rVert\le\frac1{m_{t,j}}\sum_{l\in G_{t,j}}
\lVert\Phi_\circ-\Phi(x_{t,l})\rVert\le r_t(b_t)$, and by the triangle
inequality $\lVert\Phi(x_{t,i})-\bar\Phi_{t,j}\rVert\le2\,r_t(b_t)$ for every
member $i$. By \cref{eq:th_stack}, applied to these lifts, for every head
\begin{equation}
  \begin{aligned}
  \bigl\lVert k_{t,i}-\bar k_{t,j}\bigr\rVert&\le2\,r_t(b_t),\\
  \sqrt{\gamma_v}\,\bigl\lVert v_{t,i}-\bar v_{t,j}\bigr\rVert&\le2\,r_t(b_t).
  \end{aligned}
  \label{eq:th_radius}
\end{equation}

\subsection{Delivery}
\label{app:theory_delivery}

Fix a query head and the key/value head it reads, and number the groups of
all frames $j\in[B]$. For group $G_j$ with $m_j$ members let
$d_i=k_i-\bar k_j$ be the key deviations,
\[
  \begin{gathered}
  \Sigma_j=\frac1{m_j}\sum_{i\in G_j}d_id_i^{\top},\qquad
  \eta_j=\max_{i\in G_j}\lVert d_i\rVert,\\
  \omega_j=\frac1{m_j}\sum_{i\in G_j}\lVert v_i-\bar v_j\rVert ,
  \end{gathered}
\]
the key covariance, the key radius and the mean value deviation of the group.
Let $p_i(q)=e^{q\cdot k_i}/\int e^{q\cdot k}\,d\nu_{\mathbf 1}$ be the
attention probability of visual token $i$ in the uncompressed read, and
$P_j(q)=\sum_{i\in G_j}p_i(q)$ the group's probability.

\begin{lemma}[exact group identity]
\label{lem:group_identity}
For every query $q$,
\begin{equation}
  \begin{aligned}
  \sum_{i\in G_j}e^{q\cdot k_i}
  &=m_j\,e^{q\cdot\bar k_j}\cdot\frac1{m_j}\sum_{i\in G_j}e^{q\cdot d_i}\\
  &=\exp\bigl(q\cdot\bar k_j+\log m_j+\psi_j(q)\bigr),\\
  \psi_j(q)&=\log\frac1{m_j}\sum_{i\in G_j}e^{q\cdot d_i},
  \end{aligned}
  \label{eq:th_identity}
\end{equation}
and $0\le\psi_j(q)\le\lVert q\rVert\,\eta_j$, with $\psi_j(q)=0$ exactly when
$q\cdot d_i=0$ for all $i\in G_j$. Consequently, if every group is replaced by
one token with key $\bar k_j$, value $\bar v_j$ and score bias
$\beta^{*}_j(q)=\log m_j+\psi_j(q)$, then each such token receives exactly
$P_j(q)$, the probabilities of all other tokens are unchanged, and for
$\lVert q\rVert\le\rho$ the read $F^{*}$ satisfies
\begin{equation}
  \bigl\lVert F^{*}-\mathrm{Attn}(q;\nu_{\mathbf 1})\bigr\rVert
  \le\sum_jP_j(q)\,\bigl(e^{2\rho\eta_j}-1\bigr)\,\omega_j .
  \label{eq:th_tilt}
\end{equation}
\end{lemma}
\begin{proof}
The first line of \cref{eq:th_identity} is $k_i=\bar k_j+d_i$, the second
is the definition of $\psi_j$. Since $\sum_id_i=0$, Jensen's inequality gives
$\psi_j\ge0$ with equality exactly when all $q\cdot d_i$ are equal, hence
zero; $q\cdot d_i\le\lVert q\rVert\eta_j$ gives the upper bound. With the
bias $\beta^{*}_j$ the delivered token contributes
$e^{q\cdot\bar k_j+\beta^{*}_j(q)}=\sum_{i\in G_j}e^{q\cdot k_i}$ to the
denominator, so the denominator and every probability outside the group are
unchanged and the token receives $P_j(q)$. The reads then differ by
$\sum_jP_j(q)(\bar v_j-v^{q}_j)$, where
$v^{q}_j=\sum_{i\in G_j}\pi_iv_i$ is the value the group returns to $q$ and
$\pi_i=e^{q\cdot d_i}/\sum_{l\in G_j}e^{q\cdot d_l}$. As
$\sum_i(\pi_i-\tfrac1{m_j})=0$,
$v^{q}_j-\bar v_j=\sum_i(\pi_i-\tfrac1{m_j})(v_i-\bar v_j)$, and
$\lvert q\cdot d_i\rvert\le\rho\eta_j$ gives
$\lvert\pi_i-\tfrac1{m_j}\rvert\le(e^{2\rho\eta_j}-1)/m_j$.
\end{proof}
\noindent
\emph{Zeroth order.} Dropping $\psi_j$ leaves $\beta_j=\log m_j$, the mass
bias of \cref{eq:massbias} (\cref{lem:mass}); this is the first term of the
bias of the main text (\cref{eq:quadbias}). Because $\psi_j\ge0$, the
unnormalized weight
$m_je^{q\cdot\bar k_j}$ it gives a group is never more than the exact
$\sum_{i\in G_j}e^{q\cdot k_i}$, and is less whenever the query has a
component along a key deviation. After normalization this says that the total
probability on the visual tokens is at most its exact value and the
probability of every token in $\mathcal{O}$ is at least its exact value; a
single group can still get more than $P_j(q)$ when others lose
more. The residual \cref{eq:th_tilt} is the values' within-group tilt, which no
key-side bias removes.

\begin{lemma}[second-order expansion]
\label{lem:cumulant}
For every query $q$,
\begin{equation}
  \begin{gathered}
  \psi_j(q)=\tfrac12\,q^{\top}\Sigma_jq+\xi_j(q),\\
  \lvert\xi_j(q)\rvert\le\tfrac13\max_{i\in G_j}\lvert q\cdot d_i\rvert^{3}
  \le\tfrac13\bigl(\lVert q\rVert\,\eta_j\bigr)^{3}.
  \end{gathered}
  \label{eq:th_cumulant}
\end{equation}
\end{lemma}
\begin{proof}
Let $Y$ take the values $q\cdot d_i$, $i\in G_j$, with equal probability,
let $y=\max_i\lvert q\cdot d_i\rvert$ and
$f(\theta)=\log\mathbb{E}\,e^{\theta Y}=\psi_j(\theta q)$. Then $f(0)=0$,
$f'(0)=\mathbb{E}Y=0$, $f''(0)=\operatorname{Var}Y=q^{\top}\Sigma_jq$, and
$f'''(\theta)$ is the third central moment of $Y$ under the law tilted by
$e^{\theta Y}$. Under any law $Y$ lies in an interval of width at most $2y$,
so $\lvert Y-\mathbb{E}Y\rvert\le2y$ and $\operatorname{Var}Y\le y^{2}$, and
the third central moment is at most $2y\operatorname{Var}Y\le2y^{3}$ in
absolute value. Taylor's theorem gives
$\lvert f(1)-\tfrac12f''(0)\rvert\le\sup_\theta\lvert f'''(\theta)\rvert/6
\le y^{3}/3$.
\end{proof}
\noindent
The remainder collects the cumulants of order three and higher of the
projected deviations; it is cubic in $\lVert q\rVert\eta_j$ where the
retained term is quadratic, so it is small when the key radius is small
against $1/\rho$, and $\eta_j\le2\,r_t(b_t)$ for a group of frame $t$ by
\cref{eq:th_radius}. The function $\psi_j$ is defined by an average over a
finite group, so it is never exactly a Gaussian log-moment-generating
function; the comparison holds for its population analogue, in which that
average is replaced by the expectation under $\mathcal{N}(0,\Sigma_j)$. If
$d$ is drawn from $\mathcal{N}(0,\Sigma_j)$, then $q\cdot d$ is
Gaussian with variance $q^{\top}\Sigma_jq$ and
$\log\mathbb{E}\,e^{q\cdot d}=\tfrac12\,q^{\top}\Sigma_jq$ for every $q$,
since all cumulants above the second vanish, so for the population analogue
the quadratic term is the whole function. In this sense $\xi_j$ measures how
far a group's projected deviations are from Gaussian.

\begin{lemma}[low-rank factor and rank selection]
\label{lem:lowrank}
Let $\Sigma_j=\sum_{l=1}^{d_h}\lambda_{j,l}u_{j,l}u_{j,l}^{\top}$ be an
eigendecomposition with $(u_{j,l})_{l=1}^{d_h}$ an orthonormal basis of
$\mathbb{R}^{d_h}$ and $\lambda_{j,1}\ge\lambda_{j,2}\ge\dots\ge\lambda_{j,d_h}\ge0$;
we set $\lambda_{j,l}=0$ for $l>d_h$. Let $S_j$
be the kept directions and $L_j$ the matrix of columns
$\sqrt{\lambda_{j,l}}\,u_{j,l}$, $l\in S_j$.
\begin{enumerate}
\item[(i)] For every $q$,
\[
  \tfrac12q^{\top}\Sigma_jq-\tfrac12\lVert L_j^{\top}q\rVert^{2}
  =\tfrac12\sum_{l\notin S_j}\lambda_{j,l}\,(q\cdot u_{j,l})^{2},
\]
which lies in $[0,\tfrac12\lVert q\rVert^{2}\max_{l\notin S_j}\lambda_{j,l}]$.
If $S_j=\{1,\dots,n\}$ with $0\le n\le d_h$, its supremum over
$\lVert q\rVert\le\rho$ is $\tfrac12\rho^{2}\lambda_{j,n+1}$ (zero for
$n=d_h$), and no symmetric matrix of rank at most
$n$ in place of $L_jL_j^{\top}$ has a smaller supremum of the absolute error.
\item[(ii)] Restore the head index: for key/value head $h$ let
$\Sigma_{h,j}$, $\lambda_{h,j,l}$, $u_{h,j,l}$ and $S_{h,j}$ be as above, and
let $Q(h)$ be the set of query heads that read $h$, all using the same
$L_{h,j}$. Assume the query of query head $h'$ is random with second moment
$\Sigma_q^{h'}=\mathbb{E}[qq^{\top}]$, and define the score
\[
  \zeta_{h,j,l}=\lambda_{h,j,l}\;u_{h,j,l}^{\top}
  \Bigl(\sum_{h'\in Q(h)}\Sigma_q^{h'}\Bigr)u_{h,j,l} .
\]
Then the expected error of (i), summed over groups, key/value heads and the
query heads reading them, is
$\tfrac12\sum_{(h,j,l):\,l\notin S_{h,j}}\zeta_{h,j,l}$. Among all choices of
subsets $S_{h,j}$ of these eigen-directions with
$\sum_{h,j}\lvert S_{h,j}\rvert=n_{\mathrm{tot}}$, for an integer
$0\le n_{\mathrm{tot}}\le BH_{\mathrm{kv}}d_h$, it is minimized by keeping the $n_{\mathrm{tot}}$ triples
$(h,j,l)$ with the largest scores, ties broken arbitrarily; that is, by one
threshold on $\zeta$ common to all groups and heads.
\end{enumerate}
\end{lemma}
\begin{proof}
(i) $L_jL_j^{\top}=\sum_{l\in S_j}\lambda_{j,l}u_{j,l}u_{j,l}^{\top}$, so the
difference is the stated sum; it is non-negative and at most
$\tfrac12\max_{l\notin S_j}\lambda_{j,l}\sum_l(q\cdot u_{j,l})^{2}
\le\tfrac12\lVert q\rVert^{2}\max_{l\notin S_j}\lambda_{j,l}$, since the
$u_{j,l}$ form an orthonormal basis. For the top-$n$ set with $n<d_h$ the
bound is attained at $q=\rho\,u_{j,n+1}$; for $n=d_h$ the error is zero. For a symmetric $A$ the
supremum of $\lvert q^{\top}(\Sigma_j-A)q\rvert$ over the ball is
$\rho^{2}\lVert\Sigma_j-A\rVert_{\mathrm{op}}$, which is at least
$\rho^{2}\lambda_{j,n+1}$ when $A$ has rank at most $n$ (the
Eckart--Young--Mirsky theorem in the operator norm~\citep{mirsky1960symmetric}).
(ii) $\mathbb{E}(q\cdot u)^{2}=u^{\top}\Sigma_q^{h'}u$ for each query head
gives the expectation. The objective is a sum of non-negative scores over the
discarded triples under a cardinality constraint on the kept ones, so keeping
the largest scores is optimal.
\end{proof}
\noindent
\emph{Second-order delivery.} The method of the main text adds the retained
quadratic term to the mass bias (\cref{eq:quadbias}),
\begin{equation}
  \beta_j(q)=\log m_j+\tfrac12\bigl\lVert L_j^{\top}q\bigr\rVert^{2},
  \label{eq:th_bias}
\end{equation}
and the mass bias alone is the case $S_j=\emptyset$. There is one factor
$L_j$ per group and key/value head. The method of the main text
(\cref{sec:method_mpd}) keeps the $n_{\mathrm{tot}}$ eigen-directions with the
largest eigenvalues over all groups and key/value heads, with
$n_{\mathrm{tot}}$ the integer nearest to $\bar nBH_{\mathrm{kv}}$ for a mean
rank $\bar n$. A direction with zero eigenvalue contributes nothing to $L_j$,
so the realized mean rank is at most $\bar n$ up to that rounding. Two
properties of this rule follow from the lemma. First, every kept set
$S_{h,j}$ is a top set of its group up to the ordering of equal eigenvalues:
if $l\in S_{h,j}$ and $\lambda_{h,j,l'}>\lambda_{h,j,l}$, then $l'$ has a
larger eigenvalue than a kept direction and is kept too, so after relabeling
the eigenvectors within each eigenspace, which leaves the eigendecomposition
valid, $S_{h,j}=\{1,\dots,\lvert S_{h,j}\rvert\}$ and (i) applies to every
group. Second,
if $\Sigma_q^{h'}=\sigma^{2}I$ for one $\sigma>0$ and all query heads, and
the sets $Q(h)$ have one size $\lvert Q\rvert$, then
$\zeta_{h,j,l}=\sigma^{2}\lvert Q\rvert\,\lambda_{h,j,l}$ and ranking by
eigenvalue is the minimizer of (ii). The optimality of eigenvalue ranking is
claimed only under this isotropy assumption; for other query moments (ii)
selects by $\zeta$, which may differ from eigenvalue ranking, and the
eigenvalue rule is then not covered by (ii). Three further limits of (ii)
should be kept in mind. It is optimal only among subsets of the
eigen-directions of each $\Sigma_{h,j}$: when the summed query moment is not
a multiple of the identity, the factor that minimizes the expected error
among factors $L$ of rank at most $n$ with $LL^{\top}\preceq\Sigma_{h,j}$
need not be spanned by eigenvectors of $\Sigma_{h,j}$. For example, with
$d_h=2$, $n=1$, $\Sigma=\mathrm{diag}(2,1)$ and summed query moment
$S=\bigl(\begin{smallmatrix}1&1\\1&1\end{smallmatrix}\bigr)$, the expected
error of a factor is $\tfrac12\operatorname{tr}\bigl(S(\Sigma-LL^{\top})\bigr)
=\tfrac12\bigl(3-\lVert L^{\top}(1,1)^{\top}\rVert^{2}\bigr)$. Keeping the
eigen-direction $e_1$ or $e_2$ gives $L=\sqrt2\,e_1$ or $L=e_2$ and error
$\tfrac12$ or $1$, while $L=(2,1)^{\top}/\sqrt3=\Sigma^{1/2}w$ with
$w=(\sqrt2,1)^{\top}/\sqrt3$ a unit vector satisfies
$LL^{\top}=\Sigma^{1/2}ww^{\top}\Sigma^{1/2}\preceq\Sigma$ and gives error
$0$, and it is not an eigenvector of $\Sigma$. With repeated
eigenvalues the scores depend on the eigenbasis chosen. A kept set chosen by
$\zeta$ need not be a top-$n$ set, so the supremum statement of (i) does not
apply to it. Finally, the objective is the unweighted sum of the bias errors,
not the read error, which is bounded next.

\subsection{Composition}
\label{app:theory_compose}

By \cref{lem:commute}, the delivered token $\tilde x_j$ of
\cref{eq:delivery} is read with key $c_j\bar k_j$ and value $c_j\bar v_j$,
where $c_j=\sqrt{D}/\lVert\bar y_j\rVert$ is the RMSNorm scale of the
delivered direction $\bar y_j$. Since $\bar y_j$ is the mean of the vectors
$\sqrt{D}\,\hat x_i$,
\begin{equation}
  \begin{aligned}
  c_j&=(1-\tau_j)^{-1/2},\\
  \tau_j&=\frac1{m_j}\sum_{i\in G_j}
  \Bigl\lVert\hat x_i-\frac1{m_j}\sum_{l\in G_j}\hat x_l\Bigr\rVert^{2},
  \end{aligned}
  \label{eq:th_radial}
\end{equation}
so $c_j\ge1$, with equality exactly when the members of the group share one
direction ($\tau_j<1$ whenever $\bar y_j\neq0$, which \cref{eq:delivery}
requires of every group).

\begin{theorem}[delivered read]
\label{thm:delivered}
Assume \textup{(A1)--(A3)}, that every group is non-empty (as under
\cref{eq:th_distinct}) and that $\bar y_j\neq0$ for every group, as
\cref{eq:delivery} requires. Fix a query head and a query with
$\lVert q\rVert\le\rho$. Let $\tilde F$ be the read of the compressed
context, in which group $j$ is one token with key $c_j\bar k_j$, value
$c_j\bar v_j$ and bias \cref{eq:th_bias} for some kept sets $S_j$, possibly
empty. Let $\lambda^{\mathrm{d}}_j=\max_{l\notin S_j}\lambda_{j,l}$ be the
largest discarded eigenvalue (zero if none is discarded, $\lambda_{j,1}$ if
$S_j=\emptyset$) and $c=\max_jc_j$. Then
\begin{equation}
  \begin{aligned}
  &\bigl\lVert\tilde F-\mathrm{Attn}(q;\nu_{\mathbf 1})\bigr\rVert\\
  &\quad\le\sum_jP_j(q)\,\bigl(e^{2\rho\eta_j}-1\bigr)\,\omega_j\\
  &\qquad+2V\max_j\Bigl[\tfrac13(\rho\,\eta_j)^{3}
        +\tfrac12\rho^{2}\lambda^{\mathrm{d}}_j\Bigr]\\
  &\qquad+e^{2\rho(c-1)K}\,(c-1)\,(1+2\rho K)\,V .
  \end{aligned}
  \label{eq:th_delivered}
\end{equation}
\end{theorem}
\begin{proof}
Three steps. (a) Tokens $(\bar k_j,\bar v_j)$ with the exact bias
$\beta^{*}_j$ differ from the uncompressed read by at most the first term
(\cref{lem:group_identity}). (b) Replace $\beta^{*}_j$ by $\beta_j$. By
\cref{lem:cumulant,lem:lowrank}(i), $\varepsilon_j=\beta^{*}_j(q)-\beta_j(q)$
satisfies $\lvert\varepsilon_j\rvert\le\tfrac13(\rho\eta_j)^{3}
+\tfrac12\rho^{2}\lambda^{\mathrm{d}}_j$. Moving the scores linearly from
$\beta^{*}$ to $\beta$ with a parameter $\theta\in[0,1]$, the read
$F(\theta)$ has derivative
$-\sum_jp_j(\theta)\,\varepsilon_j\,(\bar v_j-F(\theta))$, of norm at most
$2V\max_j\lvert\varepsilon_j\rvert$ because the values lie in the ball of
radius $V$ and the probabilities of the group tokens sum to at most one.
(c) Move each key and value from $(\bar k_j,\bar v_j)$ to
$(c_j\bar k_j,c_j\bar v_j)$ with the weights $e^{\beta_j(q)}$ held fixed. The
displacements are at most $(c-1)K$ and $(c-1)V$, and $c_j\bar v_j$ is an
actual token's value, so it obeys \cref{eq:th_KV}; \cref{eq:th_replace},
with probabilities summing to at most one, gives the third term. Summing the three by
the triangle inequality gives the claim.
\end{proof}
\noindent
\emph{Offsets.} If the projections carry offsets $b_k,b_v$, the delivered key
is $c_j(\bar k_j-b_k)+b_k$ and likewise for the value: the scale acts on the
linear part only. Write $K_{\mathrm{lin}},V_{\mathrm{lin}}$ for the
constants of \cref{eq:th_KV}, which bound the linear parts, so that keys and
values are bounded by $K_{\mathrm{lin}}+\lVert b_k\rVert$ and
$V_{\mathrm{lin}}+\lVert b_v\rVert$. Steps (a) and (b) hold as written with
$V$ the full value bound $V_{\mathrm{lin}}+\lVert b_v\rVert$ in the factor
$2V$ of the second term. In step (c) the displacements are
$(c_j-1)\lVert\bar k_j-b_k\rVert\le(c-1)K_{\mathrm{lin}}$ and
$(c_j-1)\lVert\bar v_j-b_v\rVert\le(c-1)V_{\mathrm{lin}}$, while the
factor $2\rho V$ of \cref{eq:th_replace} takes the full value bound, since the
delivered values are values of actual tokens. The third term therefore
becomes
$e^{2\rho(c-1)K_{\mathrm{lin}}}\,(c-1)\bigl(V_{\mathrm{lin}}
+2\rho K_{\mathrm{lin}}(V_{\mathrm{lin}}+\lVert b_v\rVert)\bigr)$.

\noindent
\emph{Reading the bound.} The bound of \cref{lem:quant_read} is first order
in the key and value displacements. \Cref{thm:delivered} with
$S_j=\emptyset$, the mass bias alone, is already of second order
in the group radii for the first two terms: the centroid is the mean of the
group, so the first-order term of $\psi_j$ vanishes (\cref{lem:cumulant}),
and what remains is the value tilt
$(e^{2\rho\eta_j}-1)\,\omega_j$, which is $2\rho\,\eta_j\omega_j$ to leading
order, the key term $\tfrac12\rho^{2}\lambda_{j,1}$ with
$\lambda_{j,1}\le\eta_j^{2}$, and the cubic remainder. Keeping directions
does not change the order: it replaces $\lambda_{j,1}$ by the largest
discarded eigenvalue $\lambda^{\mathrm{d}}_j$ in the key term and leaves the
value tilt and the cubic remainder as they are. A first-order key term is
present only when the representative is not the centroid, for example the
seed. By \cref{eq:th_radius}, $\eta_j\le2\,r_t(b_t)$ and
$\lambda_{j,l}\le\eta_j^{2}$ are controlled by the covering radius, and so is
$\omega_j\le2\,r_t(b_t)/\sqrt{\gamma_v}$ when $\gamma_v>0$; with
$\gamma_v=0$ the lift does not see the values and $\omega_j$ is not
controlled. The third term is the radial
scale of \cref{lem:commute}; by \cref{eq:th_radial} it depends on the spread
of the directions $\hat x_i$ within a group, which $d_\kappa$ does not bound
when $\chi_{\min}=0$ (\cref{lem:cosine}), so it is stated separately.

\noindent
\emph{Scope.} The statements cover one query head of the first decoder layer
and queries that attend to the whole video. All read bounds of
\cref{app:theory_bound,app:theory_quant,app:theory_delivery,app:theory_compose}
are for keys without the rotary rotation \textup{(A1)}. Rotary position
embedding multiplies each query and key by a position-dependent orthogonal
matrix; this preserves \cref{eq:th_KV} and the distances between tokens at
one position, but the members of a group sit at different positions and the
delivered token takes one position, so for a group that spans positions the
rotation is a term these statements do not control: with rotated keys the
group deviations no longer sum to zero, and neither $\psi_j\ge0$ nor the
vanishing first-order term carries over. The second-order term of
\cref{eq:th_bias} is evaluated with the first-layer query before the rotary
rotation, and the same value is added to the scores of every layer; the
statements cover only its effect at the first layer, whereas the mass
identity holds at every layer (\cref{lem:mass}). Propagation from read error
to task accuracy is not covered by these bounds.

\section{Derivations and Proofs}
\label{app:derivations}

In this section a key/value head is fixed unless a statement says
otherwise, and $q$, $k$, $v$ are its query, keys and values. We write
$\mathcal{Z}=\mathbb{R}^{d_h}\times\mathbb{R}^{d_h}$ for its KV space with
the product norm $\lVert(k,v)\rVert=(\lVert k\rVert^{2}+\lVert v\rVert^{2})^{1/2}$,
and for $K,V>0$\predisplaypenalty=0\relax
\[
  \Omega_{K,V}=\bigl\{(k,v)\in\mathcal{Z}:\ \lVert k\rVert\le K,\ \lVert v\rVert\le V\bigr\},
\]\predisplaypenalty=10000\relax
a compact convex set. For a Borel probability measure $\mu$ on $\Omega_{K,V}$
and a query $q$,
\[
  \begin{aligned}
  Z_q(\mu)&=\int e^{q\cdot k}\,d\mu(k,v),\\
  \mathrm{Attn}(q;\mu)&=\frac{1}{Z_q(\mu)}\int e^{q\cdot k}\,v\,d\mu(k,v),
  \end{aligned}
\]
which for finitely supported $\mu$ is \cref{eq:attn_measure,eq:th_context}
with $\mathcal{O}=\emptyset$. The same two formulas define $Z_q(\mu)>0$ and
$\mathrm{Attn}(q;\mu)$ for every finitely supported probability measure $\mu$
on $\mathcal{Z}$, the integrals being finite sums with positive weights
$e^{q\cdot k}$. The $1$-Wasserstein distance between Borel
probability measures $\mu,\tilde\mu$ on $\Omega_{K,V}$ is
\[
  W_1(\mu,\tilde\mu)=\inf_{\pi\in\Pi(\mu,\tilde\mu)}
  \int\lVert z-z'\rVert\,d\pi(z,z'),
\]
where $\Pi(\mu,\tilde\mu)$ is the set of couplings, the probability measures
on $\Omega_{K,V}\times\Omega_{K,V}$ with marginals $\mu$ and
$\tilde\mu$~\citep{villani2009optimal}; it contains $\mu\otimes\tilde\mu$,
so the infimum is finite.

\begin{definition}[compressor as a measure map]
\label{def:measure_map}
For a key/value head $h$ let $(k^{h}_i,v^{h}_i)$, $i\le N$, be the
key--value pairs of the $N$ tokens and
$\mu^{h}=\frac1N\sum_{i\le N}\delta_{(k^{h}_i,v^{h}_i)}$ their empirical
measure, each token counted once, so a pair shared by several tokens carries
their combined mass. A budget-$B$ compressor assigns to every key/value head
$h$ a probability measure $\tilde\mu^{h}$ on $\mathcal{Z}$ with support of
at most $B$ points. It is
\emph{query-agnostic $\varepsilon$-faithful at level $\rho$} if
$\sup_{\lVert q\rVert\le\rho}
\lVert\mathrm{Attn}(q;\tilde\mu^{h})-\mathrm{Attn}(q;\mu^{h})\rVert\le\varepsilon$
for every key/value head $h$. One stacked measure pushed forward to every
head, as in \cref{thm:ticket}, is a special case.
This is the strict form of query-agnosticity used throughout: uniform
approximation over the whole query ball, so no later question is served badly.
\end{definition}

\subsection{Fidelity in the Wasserstein distance}
\label{app:derivations_fidelity}

\begin{theorem}[fidelity]
\label{thm:fidelity}
Let $\rho,K,V>0$ and let $\mu,\tilde\mu$ be Borel probability measures on
$\Omega_{K,V}$. Then for every query with $\lVert q\rVert\le\rho$,
\[
  \begin{gathered}
  \bigl\lVert\mathrm{Attn}(q;\tilde\mu)-\mathrm{Attn}(q;\mu)\bigr\rVert
  \;\le\; C(\rho,K,V)\cdot W_1(\mu,\tilde\mu),\\
  C(\rho,K,V)=e^{2\rho K}\bigl(1+4\rho^{2}V^{2}\bigr)^{1/2}
  \le e^{2\rho K}\,(1+2\rho V).
  \end{gathered}
\]
\end{theorem}
\begin{proof}
Fix $q$ with $\lVert q\rVert\le\rho$ and write $F=\mathrm{Attn}(q;\mu)$,
$\tilde F=\mathrm{Attn}(q;\tilde\mu)$. For $(k,v)\in\Omega_{K,V}$ the
Cauchy--Schwarz inequality gives $\lvert q\cdot k\rvert\le\rho K$, so
$e^{-\rho K}\le e^{q\cdot k}\le e^{\rho K}$ and in particular
$Z_q(\mu),Z_q(\tilde\mu)\ge e^{-\rho K}>0$; both reads are well defined, as the
integrands are continuous on the compact set $\Omega_{K,V}$.
$\tilde F$ is the mean of $v$ under the probability measure with density
$e^{q\cdot k}/Z_q(\tilde\mu)$ relative to $\tilde\mu$, which is supported
in $\Omega_{K,V}$; as the closed ball $\{\lVert v\rVert\le V\}$ is convex,
$\lVert\tilde F\rVert\le V$.

\emph{Step 1 (a centered numerator).} Define
$g:\Omega_{K,V}\to\mathbb{R}^{d_h}$ by $g(k,v)=e^{q\cdot k}\,(v-\tilde F)$.
By the definitions of $F$ and $\tilde F$,
\[
  \int g\,d\mu=Z_q(\mu)\,(F-\tilde F),\qquad
  \int g\,d\tilde\mu=Z_q(\tilde\mu)\,(\tilde F-\tilde F)=0 ,
\]
hence
\begin{equation}
  F-\tilde F=\frac{1}{Z_q(\mu)}\Bigl(\int g\,d\mu-\int g\,d\tilde\mu\Bigr).
  \label{eq:fid_centred}
\end{equation}

\emph{Step 2 (Lipschitz constant of $g$).} Let $z=(k,v)$ and $z'=(k',v')$ lie
in $\Omega_{K,V}$. Then
\[
  g(z)-g(z')=\bigl(e^{q\cdot k}-e^{q\cdot k'}\bigr)(v-\tilde F)
  +e^{q\cdot k'}(v-v').
\]
By the mean value theorem applied to $\exp$ between $q\cdot k$ and
$q\cdot k'$, both in $[-\rho K,\rho K]$,
$\lvert e^{q\cdot k}-e^{q\cdot k'}\rvert\le e^{\rho K}\lvert q\cdot(k-k')\rvert
\le e^{\rho K}\rho\lVert k-k'\rVert$; and
$\lVert v-\tilde F\rVert\le\lVert v\rVert+\lVert\tilde F\rVert\le2V$.
Therefore, by the Cauchy--Schwarz inequality in $\mathbb{R}^{2}$,
\[
  \begin{aligned}
  \lVert g(z)-g(z')\rVert
  &\le e^{\rho K}\bigl(2\rho V\lVert k-k'\rVert+\lVert v-v'\rVert\bigr)\\
  &\le e^{\rho K}\bigl(1+4\rho^{2}V^{2}\bigr)^{1/2}\,\lVert z-z'\rVert .
  \end{aligned}
\]

\emph{Step 3 (transport).} Let $\pi\in\Pi(\mu,\tilde\mu)$. Since $g$ is
bounded and continuous, $\int g\,d\mu-\int g\,d\tilde\mu
=\int\bigl(g(z)-g(z')\bigr)\,d\pi(z,z')$, and by Step 2
\[
  \Bigl\lVert\int g\,d\mu-\int g\,d\tilde\mu\Bigr\rVert
  \le e^{\rho K}\bigl(1+4\rho^{2}V^{2}\bigr)^{1/2}
  \int\lVert z-z'\rVert\,d\pi(z,z').
\]
Taking the infimum over $\pi$, dividing by $Z_q(\mu)\ge e^{-\rho K}$ and using
\cref{eq:fid_centred} gives the first claim. The second is
$(1+4\rho^{2}V^{2})^{1/2}\le1+2\rho V$.
\end{proof}
\noindent
Only the elementary direction of the Kantorovich--Rubinstein duality enters
Step 3: for any coupling, the difference of the integrals of a Lipschitz
function is at most its Lipschitz constant times the transport cost. The
duality theorem~\citep[Chs.~5--6]{villani2009optimal} states
that the supremum of such differences over $1$-Lipschitz functions equals
$W_1$, so no smaller transport quantity can replace $W_1$ in a bound of this
form that holds for all $1$-Lipschitz test functions. For finitely supported
measures the coupling argument after \cref{lem:replace} gives the same bound
with the same constant $C(\rho,K,V)$, through the same Cauchy--Schwarz step;
the theorem above removes only the finite-support restriction.

\begin{lemma}[transport by an assignment]
\label{lem:assignment_transport}
Let $\mu$ be a Borel probability measure on $\Omega_{K,V}$ and
$T:\Omega_{K,V}\to\Omega_{K,V}$ Borel measurable, and let
$\tilde\mu=T_{\#}\mu$ be the image measure. Then
$W_1(\mu,\tilde\mu)\le\int\lVert z-T(z)\rVert\,d\mu(z)$, and hence, for
$\lVert q\rVert\le\rho$,
$\lVert\mathrm{Attn}(q;\tilde\mu)-\mathrm{Attn}(q;\mu)\rVert
\le C(\rho,K,V)\int\lVert z-T(z)\rVert\,d\mu(z)$.
The same two bounds hold, with $\frac1N\sum_i\lVert z_i-z_i'\rVert$ in place
of the integral, for $\mu=\frac1N\sum_{i\le N}\delta_{z_i}$ and
$\tilde\mu=\frac1N\sum_{i\le N}\delta_{z_i'}$ with $z_i,z_i'\in\Omega_{K,V}$,
the points not necessarily distinct and $z_i'$ not necessarily a function
of $z_i$.
\end{lemma}
\begin{proof}
The image of $\mu$ under $z\mapsto(z,T(z))$ is a coupling of $\mu$ and
$\tilde\mu$ whose cost is $\int\lVert z-T(z)\rVert\,d\mu$. In the finite
form, $\pi=\frac1N\sum_i\delta_{(z_i,z_i')}$ is a probability measure on
$\Omega_{K,V}\times\Omega_{K,V}$ whose first marginal is
$\frac1N\sum_i\delta_{z_i}=\mu$ and whose second is
$\frac1N\sum_i\delta_{z_i'}=\tilde\mu$, and its cost is
$\frac1N\sum_i\lVert z_i-z_i'\rVert$. In both cases $W_1$ is at
most the cost, and the read bound is \cref{thm:fidelity}.
\end{proof}
\noindent
For the empirical measure $\frac1N\sum_{i\le N}\delta_{z_i}$ of $N$ token
pairs and an assignment of every token to
one of $B$ representatives in $\Omega_{K,V}$ (an assignment of token indices,
so two tokens with the same pair may go to different representatives),
the finite form applies and $\tilde\mu$ puts mass $m_j/N$ on
representative $j$, where $m_j$ is the number of tokens assigned to it, and
the bound is $C$ times the mean distance from a token to its representative,
the quantization cost. Representatives with $m_j=0$ carry no mass and are
dropped; by \cref{lem:mass} the weighted measure is exactly what attention
reads when every remaining representative $j$ carries the bias $\log m_j$.

\subsection{Decision and delivery}
\label{app:derivations_delivery}

\begin{lemma}[decision--delivery commutation, up to a radial scale]
\label{lem:commute}
Write $\Phi=s\cdot A$ with
$A(x)=\bigl(W_k(g\odot x),\sqrt{\gamma_v}\,W_v(g\odot x)\bigr)$ linear and
$s(x)=\sqrt{D}/\lVert x\rVert$ for $x\neq0$, as in \cref{eq:lift}. Let $G$
be a non-empty group of non-zero tokens and
$\bar y=\frac{1}{|G|}\sum_{i\in G}s(x_i)\,x_i$ the delivered direction. Then
\[
  A(\bar y)=\operatorname*{mean}_{i\in G}\Phi(x_i),
\]
and if $\bar y\neq0$, also
$\Phi(\bar y)=s(\bar y)\cdot\operatorname*{mean}_{i\in G}\Phi(x_i)$.
\end{lemma}
\begin{proof}
$\mathrm{RN}(x)=\sqrt{D}\,(g\odot x)/\lVert x\rVert=g\odot(s(x)\,x)$, so
$\Phi(x)=A(s(x)\,x)=s(x)\,A(x)$ by linearity of $A$. Linearity gives
$A(\bar y)=\frac1{|G|}\sum_iA(s(x_i)\,x_i)=\frac1{|G|}\sum_i\Phi(x_i)$. If
$\bar y\neq0$, then $\Phi(\bar y)=s(\bar y)\,A(\bar y)$, the second identity.
\end{proof}
\noindent
Consequently the decoder reads the delivered token as the metric-space
centroid its group was evaluated on, in direction exactly and in magnitude up
to one positive scalar per group. Since $\Phi(c\,\bar y)=\Phi(\bar y)$ for
every $c>0$, no rescaling of $\bar y$ removes that scalar. The delivered
token of \cref{eq:delivery} is the rescaling of $\bar y$ to the group's mean
token norm; for a group $G=\{i\}$ it is
$\lVert x_i\rVert\,s(x_i)x_i/\lVert s(x_i)x_i\rVert=x_i$, the token itself.
A vector off the line of
$\bar y$ can remove it when $A$ has a non-trivial kernel, as it does whenever
$2H_{\mathrm{kv}}d_h<D$ (\cref{lem:cosine}): for $w\neq0$ with $A(w)=0$,
the norm $\lVert\bar y+\theta w\rVert$ is continuous in $\theta$, equals
$\lVert\bar y\rVert\le\sqrt{D}$ at $\theta=0$ (a mean of vectors of norm
$\sqrt{D}$) and tends to infinity, so some $\theta\ge0$ gives
$\lVert\bar y+\theta w\rVert=\sqrt{D}$; that vector is non-zero, so
$\Phi(\bar y+\theta w)=s(\bar y+\theta w)\,A(\bar y+\theta w)
=A(\bar y)=\operatorname*{mean}_{i\in G}\Phi(x_i)$.
Neither this correction nor a free choice of radial scale is used, because
the delivered vector also enters the residual stream, which carries it into
the later layers, whose weights need not annihilate the component
$\theta w$ nor be invariant to the norm; delivering at the group's mean token
norm keeps groups of size one exact, as shown above. For the plain mean
$\bar x=\frac1{|G|}\sum_{i\in G}x_i$ instead of $\bar y$, linearity of $A$
and $\Phi(x_i)=s(x_i)A(x_i)$ give
$A(\bar x)=\frac1{|G|}\sum_{i\in G}\frac{\lVert x_i\rVert}{\sqrt D}\,\Phi(x_i)$,
a mean of the $\Phi(x_i)$ weighted by token norm; it is a positive multiple of
$\operatorname*{mean}_{i\in G}\Phi(x_i)$ whenever all $\lVert x_i\rVert$,
$i\in G$, are equal, and in general it is not. That variant is kept as an
ablation flag. The scalar is
$c_j=s(\bar y_j)\ge1$ (\cref{eq:th_radial}).

\begin{lemma}[exact mass identity]
\label{lem:mass}
For any query $q$, keys and values $\{(k_j,v_j)\}_{j\le B}$ and masses
$m_j>0$,
\[
  \begin{aligned}
  &\textstyle\sum_j\mathrm{softmax}_j\bigl(q\cdot k_j+\log m_j\bigr)\,v_j\\
  &\qquad=\frac{\sum_j m_j\,e^{q\cdot k_j}\,v_j}{\sum_j m_j\,e^{q\cdot k_j}}
  =\mathrm{Attn}(q;\tilde\mu),\\
  &\qquad\tilde\mu=\textstyle\bigl(\sum_lm_l\bigr)^{-1}\sum_j m_j\,\delta_{(k_j,v_j)}.
  \end{aligned}
\]
\end{lemma}
\begin{proof}
$e^{q\cdot k_j+\log m_j}=m_j\,e^{q\cdot k_j}$; substitute into numerator and
denominator of the softmax, and divide both by $\sum_lm_l$. The bias does not
depend on $q$, so the identity holds per query, per head and per layer.
\end{proof}

\subsection{Allocation and seeding}
\label{app:derivations_alloc}

\begin{lemma}[greedy allocation is exact under convexity]
\label{lem:greedy}
Let $u_t=\min(N_f,b_{\max})$ and $L\le B\le\sum_tu_t$, and let each
$\bar D_t:\{1,\dots,u_t\}\to\mathbb{R}$ be convex, that is, its marginal gains
$g_t(b)=\bar D_t(b)-\bar D_t(b+1)$, $1\le b<u_t$, are non-increasing in $b$.
Start from $b_t=1$ for every $t$ and repeat $B-L$ times: among the frames
with $b_t<u_t$ choose one with the largest $g_t(b_t)$, ties broken
arbitrarily, and increase its $b_t$ by one. The result minimizes
$\sum_t\bar D_t(b_t)$ over $\Delta_B$ of \cref{eq:waterfill}.
\end{lemma}
\begin{proof}
Let $U=\{(t,\beta):1\le\beta<u_t\}$ and give $(t,\beta)\in U$ the value
$g_t(\beta)$. To $b\in\Delta_B$ associate
$P(b)=\{(t,\beta):1\le\beta<b_t\}\subseteq U$, a set of $B-L$ elements;
telescoping gives
\[
  \textstyle\sum_t\bar D_t(b_t)=\sum_t\bar D_t(1)-\sum_{(t,\beta)\in P(b)}g_t(\beta).
\]
It therefore suffices to show that the greedy split $b^{\mathrm g}$ satisfies
$\sum_{P(b^{\mathrm g})}g\ge\sum_{S}g$ for every $S\subseteq U$ with
$\lvert S\rvert=B-L$; the sets $P(b)$ are among these $S$. Each round of the
greedy procedure adds the element $(t,b_t)$ to the selected set, starting
from the empty set. Before the round, the elements of $U$ not yet selected in
frame $t$ are $(t,\beta)$ with $b_t\le\beta<u_t$, and since $g_t$ is
non-increasing the largest of their values is $g_t(b_t)$. Hence every round
selects an element of largest value among those not yet selected, the values
selected are non-increasing from round to round, and the final set
$G=P(b^{\mathrm g})$ satisfies $g(e)\ge g(e')$ for all $e\in G$ and
$e'\in U\setminus G$. For $S$ as above, $\lvert S\setminus G\rvert
=\lvert G\setminus S\rvert$, and every value in $G\setminus S$ is at least
every value in $S\setminus G$, so $\sum_Gg\ge\sum_Sg$. Finally
$b^{\mathrm g}\in\Delta_B$: $B\le\sum_tu_t$ guarantees a frame with
$b_t<u_t$ in each round, and the rounds add $B-L$ to $\sum_tb_t=L$.
\end{proof}
\noindent
This is the marginal-analysis principle for separable convex resource
allocation~\citep{fox1966discrete}. In \cref{alg:massvid} the argmax runs
over the frames with $r_t(b_t)>0$; the gain $\bar D_t(b_t)-\bar D_t(b_t+1)$
it compares is defined only for $b_t<u_t$, so we read that argmax as running
over the frames with $r_t(b_t)>0$ and $b_t<u_t$. Since the seed sets are nested, $D_t$ is
non-increasing and non-negative; its lower convex envelope $\bar D_t$ is then
non-negative, non-increasing (it is convex and agrees with $D_t$ at the
right end of its domain, where $D_t$ attains its minimum) and therefore has
$g_t\ge0$. A frame with $r_t(b_t)=0$ has $D_t(b)=0$, hence $\bar D_t(b)=0$,
for every $b\ge b_t$, so the gains it is excluded from are all zero, never
larger than the gain chosen. The lemma therefore also covers that rule in
every round that has a frame with $r_t(b_t)>0$ and $b_t<u_t$. In a round
with no such frame, \cref{alg:massvid} as written specifies no choice. A
frame with $b_t<u_t$ still exists, since $\sum_tb_t<B\le\sum_tu_t$, and every
such frame then has $r_t(b_t)=0$, so all gains not yet selected are zero;
increasing any frame with $b_t<u_t$ selects an element of largest value, and
the proof of the lemma applies unchanged. This extended rule keeps the split
optimal but can create an empty group: the seed it adds is at
$d_\kappa$-distance $r_t(b_t)=0$ from an earlier seed, so every token is at
the same distance from both, and the smallest-index tie-break of
\cref{eq:delivery} assigns no token to it. For instance, a frame of four
tokens with the same lift and $b_t=2$ has group sizes $4$ and $0$. The
statements below that use the groups therefore assume that no such round
occurs.

\begin{lemma}[$2$-approximation by farthest-point sampling~\citep{gonzalez1985clustering}]
\label{lem:fps}
Fix a frame $t$ and write $p_i=\Phi(x_{t,i})$, so that
$d_\kappa(x_{t,i},x_{t,l})=\lVert p_i-p_l\rVert$ is a pseudometric on the
frame's tokens and satisfies the triangle inequality. Let the seed order
$\sigma_t$ be as in \cref{eq:curves}: $\sigma_t(1)$ arbitrary, and for
$l\ge1$, $\sigma_t(l+1)$ a token attaining
$\max_i\min_{r\le l}d_\kappa(x_{t,i},x_{t,\sigma_t(r)})$. For
$1\le b\le N_f$ let
\[
  r^{\mathrm{opt}}_t(b)=\min_{Y}\ \max_{i\le N_f}\ \min_{y\in Y}\lVert p_i-y\rVert ,
\]
the minimum over sets $Y$ of at most $b$ points of the lifted space. Then
$r_t(b)\le2\,r^{\mathrm{opt}}_t(b)$. The same holds a fortiori when the
centers are restricted to the frame's tokens.
\end{lemma}
\begin{proof}
The minimum defining $r^{\mathrm{opt}}_t(b)$ is attained, since the objective
is continuous in $Y$ and it suffices to consider $Y$ in a compact set (the
closed ball of radius $2\max_i\lVert p_i\rVert$ about the origin; replacing
any center farther out by $0$ does not increase the objective). If
$r_t(b)=0$ there is nothing to prove; let $r_t(b)>0$. By definition
$r_t(l)=\max_i\min_{r\le l}\lVert p_i-p_{\sigma_t(r)}\rVert$ is
non-increasing in $l$, and $\sigma_t(l+1)$ is at distance exactly $r_t(l)$
from its nearest earlier seed. Let $i^{*}$ attain $r_t(b)$ and consider the
$b+1$ points $p_{\sigma_t(1)},\dots,p_{\sigma_t(b)},p_{i^{*}}$. For
$1\le l<l'\le b$,
$\lVert p_{\sigma_t(l')}-p_{\sigma_t(l)}\rVert\ge r_t(l'-1)\ge r_t(b)$, and
$\lVert p_{i^{*}}-p_{\sigma_t(l)}\rVert\ge r_t(b)$ for every $l\le b$; so the
$b+1$ points are pairwise at distance at least $r_t(b)$. Let $Y$ attain
$r^{\mathrm{opt}}_t(b)$. Assigning each of the $b+1$ points to a nearest
element of $Y$, two of them, $p$ and $p'$, share an element $y$, and by the
triangle inequality
$r_t(b)\le\lVert p-p'\rVert\le\lVert p-y\rVert+\lVert y-p'\rVert
\le2\,r^{\mathrm{opt}}_t(b)$.
\end{proof}
\noindent
The choice of the first seed is immaterial: \cref{eq:curves} takes the token
farthest from the frame mean. For $k$-center in general metric spaces with
centers among the input points, the factor two cannot be improved by any
polynomial-time rule unless $\mathrm{P}=\mathrm{NP}$~\citep{hochbaum1985best}.
It does not transfer to the Euclidean instances of the lemma, whose
centers range over the whole lifted space, and we claim no optimality of the
factor two for them.

\subsection{End-to-end bound}
\label{app:derivations_compose}

\begin{theorem}[composition]
\label{thm:composition}
Assume \textup{(A1)--(A3)} of \cref{app:theory} and $\gamma_v\ge1$, let $K,V$
be the constants of \cref{eq:th_KV} and $C=C(\rho,K,V)$ that of
\cref{thm:fidelity}. Let $(\tilde X,m,\tilde\pi)=\mathcal{C}(\mathcal{X},\pi,B)$
be the output of \cref{alg:massvid} with groups $G_{t,j}$. Assume that
every round of the allocation has a frame with $r_t(b_t)>0$ and $b_t<u_t$,
so that it never takes the extended rule of the remark after
\cref{lem:greedy}, and assume $\bar y_{t,j}\neq0$ for every group, as
\cref{eq:delivery} requires. Let
the context consist of the $N$ visual tokens only ($\mathcal{O}=\emptyset$).
For a key/value head let
$\mu=\frac1N\sum_{t,i}\delta_{(k_{t,i},v_{t,i})}$ be the empirical measure
of the $N$ visual key--value pairs, $\bar k_{t,j},\bar v_{t,j}$ the mean key and value of
group $G_{t,j}$, and
$\bar\mu=\frac1N\sum_{t,j}m_{t,j}\,\delta_{(\bar k_{t,j},\bar v_{t,j})}$.
Then for every query with $\lVert q\rVert\le\rho$:
\begin{enumerate}
\item[(i)] the read of one token per group with key $\bar k_{t,j}$, value
$\bar v_{t,j}$ and bias $\log m_{t,j}$ equals $\mathrm{Attn}(q;\bar\mu)$, and
\[
  \begin{aligned}
  &\bigl\lVert\mathrm{Attn}(q;\bar\mu)-\mathrm{Attn}(q;\mu)\bigr\rVert\\
  &\qquad\le\frac{C}{N}\sum_{t,j}\sum_{i\in G_{t,j}}
  \bigl\lVert\Phi(x_{t,i})-\bar\Phi_{t,j}\bigr\rVert
  \le\frac{2C}{N}\sum_t D_t(b_t);
  \end{aligned}
\]
\item[(ii)] the read $\tilde F$ of the delivered tokens $\tilde x_{t,j}$ of
\cref{eq:delivery} with bias $\log m_{t,j}$ satisfies, with
$c=\max_{t,j}c_{t,j}$ the largest radial scale of \cref{eq:th_radial},
\[
  \begin{aligned}
  &\bigl\lVert\tilde F-\mathrm{Attn}(q;\mu)\bigr\rVert
  \le\frac{2C}{N}\sum_t D_t(b_t)\\
  &\qquad+e^{2\rho(c-1)K}\,(c-1)\,(1+2\rho K)\,V .
  \end{aligned}
\]
\end{enumerate}
The first right-hand side of (i) is the quantization cost to the centroids,
and $\sum_tD_t(b_t)$ is the objective whose convex envelope the allocation
minimizes (\cref{lem:greedy}).
\end{theorem}
\begin{proof}
By the first assumption every increase of $b_t$ happens while
$r_t(b_t)>0$, so by the argument at the start of \cref{app:theory_quant}
every group is non-empty, $m_{t,j}\ge1$, and the means
$\bar k_{t,j},\bar v_{t,j},\bar y_{t,j}$ and the bias $\log m_{t,j}$ are
defined.
(i) The first claim is \cref{lem:mass}. For each token $i\in G_{t,j}$ put
$z_i=(k_{t,i},v_{t,i})$ and $z_i'=(\bar k_{t,j},\bar v_{t,j})$. Then
$\mu=\frac1N\sum_i\delta_{z_i}$, and since group $G_{t,j}$ has $m_{t,j}$
members, $\frac1N\sum_i\delta_{z_i'}=\bar\mu$. The pair $z_i'$ is attached
to the token index, not to the value of $z_i$: two tokens with the same pair
in this head can lie in different groups, because the groups are formed in
the stacked space. All pairs, and the group means as convex
combinations of them, lie in $\Omega_{K,V}$ by \cref{eq:th_KV}. In the head
considered, by \cref{eq:th_stack} and $\gamma_v\ge1$,
\[
  \begin{aligned}
  \bigl\lVert(k_{t,i},v_{t,i})-(\bar k_{t,j},\bar v_{t,j})\bigr\rVert^{2}
  &\le\lVert k_{t,i}-\bar k_{t,j}\rVert^{2}
  +\gamma_v\lVert v_{t,i}-\bar v_{t,j}\rVert^{2}\\
  &\le\bigl\lVert\Phi(x_{t,i})-\bar\Phi_{t,j}\bigr\rVert^{2},
  \end{aligned}
\]
because the key and value of a head are blocks of $\Phi$ and the mean of the
lifts is the lift-wise mean of the keys and values. The finite form of
\cref{lem:assignment_transport} gives the first inequality and
\cref{lem:centroid_cost} the second.
(ii) By \cref{lem:commute} and \cref{eq:th_radial}, the delivered token of
group $(t,j)$ has key $c_{t,j}\bar k_{t,j}$ and value $c_{t,j}\bar v_{t,j}$
in the head considered, with $c_{t,j}=s(\bar y_{t,j})\ge1$ finite because
$\bar y_{t,j}\neq0$, and by \cref{lem:mass} it is read
with weight $m_{t,j}$. Apply \cref{lem:replace}, \cref{eq:th_replace}, to the
family of the $B$ centroid pairs with weights $m_{t,j}$, replacing each pair
by the delivered one. The values $\bar v_{t,j}$ and $c_{t,j}\bar v_{t,j}$ have
norm at most $V$, the first as a mean of values and the second as the value
of the vector $\tilde x_{t,j}$ by \cref{eq:th_KV}; the displacements are
$\Delta^{k}=(c_{t,j}-1)\lVert\bar k_{t,j}\rVert\le(c-1)K$ and
$\Delta^{v}\le(c-1)V$; and probabilities sum to one. This bounds
$\lVert\tilde F-\mathrm{Attn}(q;\bar\mu)\rVert$ by the last term; the
triangle inequality with (i) gives (ii).
\end{proof}
\noindent
\emph{Scope.} Part (i) is the error of reading the group centroids with the
mass bias, and the right-hand side is the summed seed cost on which the
allocation operates; (ii) adds the radial scale that RMSNorm imposes on any
delivered vector (\cref{lem:commute}), which $d_\kappa$ does not control
(\cref{lem:cosine}) and which is therefore kept as a separate term. The assumption on the allocation holds whenever
$B\le\sum_t\min(u_t,n_t)$, where $n_t$ is the number of distinct lifts
$\Phi(x_{t,i})$ in frame $t$. Indeed, suppose every earlier round raised a
frame with $r_t(b_t)>0$; then, as in \cref{app:theory_quant}, the first
$b_t$ seeds of each frame have pairwise distinct lifts. In the next round
$\sum_tb_t<B\le\sum_t\min(u_t,n_t)$, so some frame has $b_t<u_t$ and
$b_t<n_t$; its $b_t$ seeds then miss some lift of the frame, and
$r_t(b_t)>0$. Induction over the rounds gives the claim.
The theorem takes $\mathcal{O}=\emptyset$. With
system and text tokens present, \cref{lem:quant_read} gives both
inequalities of (i) with the same constant $C$, and the proof of (ii)
carries over unchanged, since \cref{eq:th_replace} allows tokens that are not
replaced and the probabilities of the replaced ones then sum to at most one.
The second-order bias of \cref{eq:quadbias} is
covered by \cref{thm:delivered}. All bounds govern first-layer attention
reads; via \cref{lem:mass} the mass semantics is implemented exactly at every
layer, and propagation from read error to task accuracy is measured in
\cref{sec:experiments} rather than proven.

\subsection{A duration-free budget}
\label{app:derivations_ticket}

Let $\gamma_v\ge1$ and let $\mathcal{S}=\{\Phi(x_i)\}_{i\le N}$ be the lifted
token cloud in the stacked space of \cref{def:kv_space}. Write $P_h$ for the
map taking a stacked vector $(\kappa_{h'},\sqrt{\gamma_v}\,\upsilon_{h'})_{h'}$
to $(\kappa_h,\upsilon_h)\in\mathcal{Z}$; it is linear and, as $\gamma_v\ge1$,
$1$-Lipschitz. Let $\Omega$ be the set of stacked vectors $z$ with
$P_hz\in\Omega_{K,V}$ for every head $h$, a compact convex set that
contains $\mathcal{S}$ by \cref{eq:th_KV}. For $s>0$ the covering number
$\mathcal{N}(\mathcal{S},s)$ is the least $n$ for which there are
$y_1,\dots,y_n\in\Omega$ with every point of $\mathcal{S}$ within distance
$s$ of some $y_l$. For a measure $\nu$ on $\Omega$ write
$\nu^{h}=(P_h)_{\#}\nu$.

\begin{theorem}[token ticket: existence of a duration-free budget]
\label{thm:ticket}
Let $\varepsilon,\rho>0$, $C=C(\rho,K,V)$ as in \cref{thm:fidelity},
$\mu=\frac1N\sum_i\delta_{\Phi(x_i)}$, and let the intrinsic complexity
$B^{*}_{\varepsilon}$ be the least support size of a probability measure
$\tilde\mu$ on $\Omega$ with
$\sup_{\lVert q\rVert\le\rho}\lVert\mathrm{Attn}(q;\tilde\mu^{h})
-\mathrm{Attn}(q;\mu^{h})\rVert\le\varepsilon$ for every $h$.
\begin{enumerate}
\item[(i)] $B^{*}_{\varepsilon}\le\mathcal{N}(\mathcal{S},\varepsilon/C)$,
witnessed by a measure on $\Omega$ with at most
$\mathcal{N}(\mathcal{S},\varepsilon/C)$ support points that meets the
fidelity condition for every head and whose weights $w_l$ are integer
multiples of $1/N$; its weights, though not necessarily its support points, are
realizable as the mass bias $\log(N w_l)$ of \cref{lem:mass}.
\item[(ii)] Let the tokens be partitioned into $P$ tracks, track $p$ an
ordered sequence $x_{p,1},\dots,x_{p,n_p}$ (for instance one grid position
across the $L$ frames, with $P=N_f$ and $n_p=L$), and let
$\Lambda=\sum_p\sum_{s<n_p}d_\kappa(x_{p,s},x_{p,s+1})$ be the total motion.
Then
\[
  B^{*}_{\varepsilon}\le\mathcal{N}(\mathcal{S},\varepsilon/C)
  \le P+\frac{C\,\Lambda}{2\varepsilon}.
\]
\item[(iii)] If, for every track $p$, the lifts $\Phi(x_{p,1}),\dots,
\Phi(x_{p,n_p})$ lie in this order on a rectifiable curve $\Gamma_p$ of
length $\ell_p$, then $\Lambda\le\sum_p\ell_p$; so
$B^{*}_{\varepsilon}\le P+C\sum_p\ell_p/(2\varepsilon)$ for every number of
samples per track, in particular for every frame~count~$L$.
\end{enumerate}
\end{theorem}
\begin{proof}
(i) Let $n=\mathcal{N}(\mathcal{S},\varepsilon/C)$ with centers
$y_1,\dots,y_n\in\Omega$, and let $T$ map each $\Phi(x_i)$ to a nearest
center (ties to the smallest index). Then $\tilde\mu=T_{\#}\mu$ has support
of at most $n$ points in $\Omega$ and weights in $\frac1N\mathbb{N}$. For a
head $h$, $\tilde\mu^{h}=(P_h\circ T)_{\#}\mu$ and $\mu^{h}=(P_h)_{\#}\mu$
are probability measures on $\Omega_{K,V}$, and the image of $\mu$ under
$z\mapsto(P_hz,P_hT(z))$ couples them, so, $P_h$ being $1$-Lipschitz,
\[
  W_1(\mu^{h},\tilde\mu^{h})\le\frac1N\sum_i\bigl\lVert\Phi(x_i)-T(\Phi(x_i))\bigr\rVert
  \le\frac{\varepsilon}{C}.
\]
\Cref{thm:fidelity} gives error at most $\varepsilon$ for every
$\lVert q\rVert\le\rho$ and every $h$, hence $B^{*}_{\varepsilon}\le n$, which proves (i).

(ii) Fix a track $p$, write $z_s=\Phi(x_{p,s})$ and
$\Lambda_p=\sum_{s<n_p}\lVert z_{s+1}-z_s\rVert$. Let
$\gamma:[0,\Lambda_p]\to\Omega$ be the polygonal path through
$z_1,\dots,z_{n_p}$ parametrized by arc length; it lies in $\Omega$ because
$\Omega$ is convex, passes through every $z_s$, and
$\lVert\gamma(a)-\gamma(a')\rVert\le\lvert a-a'\rvert$. With $s_0=\varepsilon/C$,
if $\Lambda_p=0$ the single center $z_1$ covers the track. Otherwise put
$n'=\lceil\Lambda_p/(2s_0)\rceil$ and centers
$\gamma(\alpha_l)$, $\alpha_l=\min\bigl((2l-1)s_0,\Lambda_p\bigr)$, $l=1,\dots,n'$.
Every $a\in[0,\Lambda_p]$ lies in some $[(2l-2)s_0,\,2ls_0]$ with $l\le n'$,
and then $\lvert a-\alpha_l\rvert\le s_0$: if $\alpha_l=(2l-1)s_0$ this is clear, and
otherwise $\Lambda_p<(2l-1)s_0$, so $0\le\alpha_l-a=\Lambda_p-a<s_0$. Hence the
track is covered by $\lceil\Lambda_p/(2s_0)\rceil\le\Lambda_p/(2s_0)+1$
centers in $\Omega$, also when $\Lambda_p=0$. Summing over tracks
gives $\mathcal{N}(\mathcal{S},s_0)\le P+\Lambda/(2s_0)$, and (i) gives the
first inequality.

(iii) For points $z_1,\dots,z_{n_p}$ in this order on $\Gamma_p$, the
polygonal sum $\sum_s\lVert z_{s+1}-z_s\rVert$ is at most the length of
$\Gamma_p$, which is the supremum of such sums over ordered points of the
curve. Summing over $p$ gives $\Lambda\le\sum_p\ell_p$.
\end{proof}
\noindent
This states the budget claim of the paper: a fixed ratio forces the token count
to scale with $N$, whereas the support a given fidelity requires is bounded
by the number of tracks plus the total motion in the KV space, which does not
grow when a fixed motion is sampled more densely. The theorem is about the
existence of a support of that size, with centers anywhere in $\Omega$; it
does not claim that \cref{alg:massvid} finds one, nor that the centers are
lifts of tokens.

\section{Additional Ablation Studies}
\makeatletter\setlength{\@fptop}{0pt}\setlength{\@dblfptop}{0pt}\makeatother
\label{app:ablation}

The additional ablations use the backbone, frame count and benchmark of
\cref{sec:exp_ablation} at the four retention ratios of
\cref{tab:published}; the visualization of delivered groups uses
$R=12.5\%$.

\begin{figure*}[t]
  \centering
  \includegraphics[width=\linewidth]{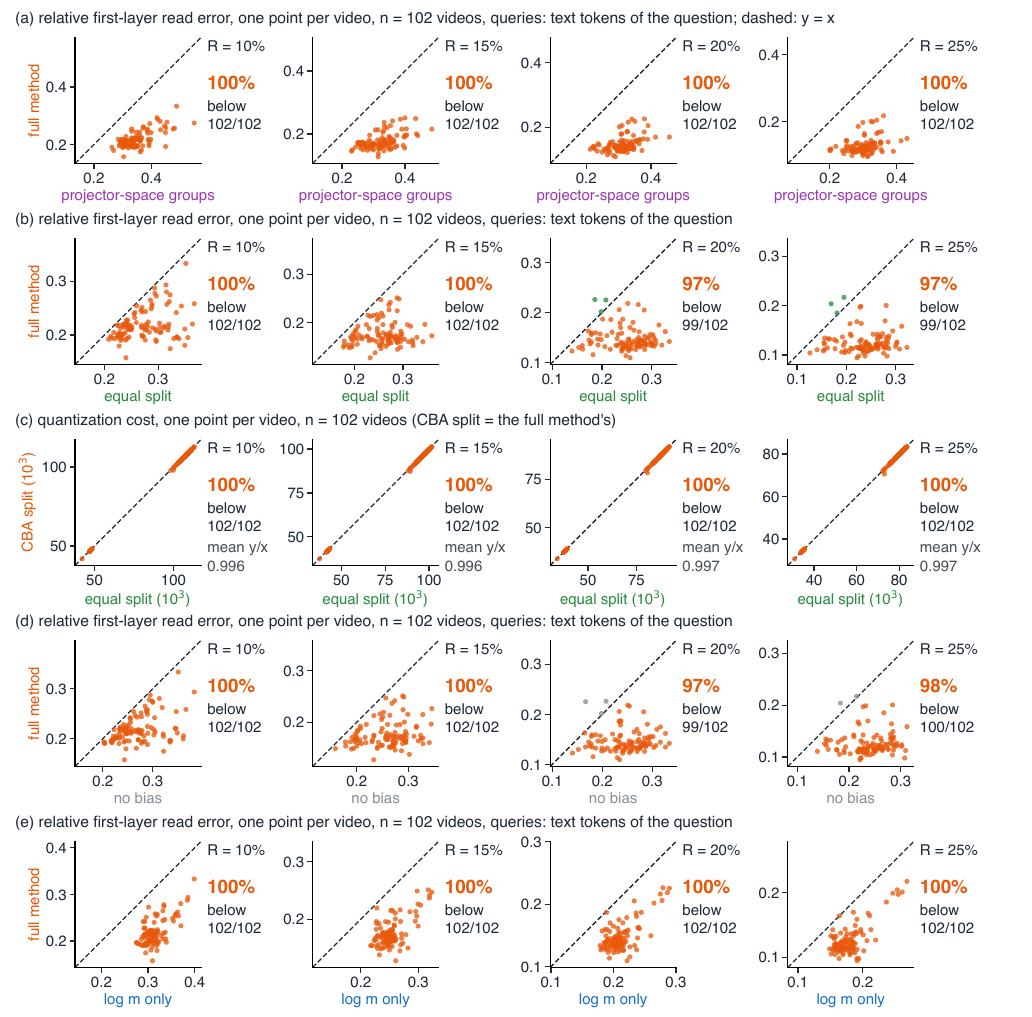}
  \caption{\textbf{Per-video comparison at all retention ratios.} One point
  per video on 102 Video-MME videos, with the full
  method on the vertical axis and one replacement on the horizontal axis; a
  point below the dashed diagonal is a video in which the full method has
  the lower value, and each panel gives the share and the number of such
  videos. Relative first-layer read error against (a) groups formed in the
  projector output space, (b) an equal split of the budget across frames,
  (d) no attention bias and (e) the bias $\log m$ without the second-order
  term. (c) Quantization cost $\sum_t D_t(b_t)$ of \cref{eq:curves} under
  the CBA split and under the equal split.}
  \label{fig:ablation_robust}
\end{figure*}

\begin{figure*}[t]
  \centering
  \includegraphics[width=\linewidth]{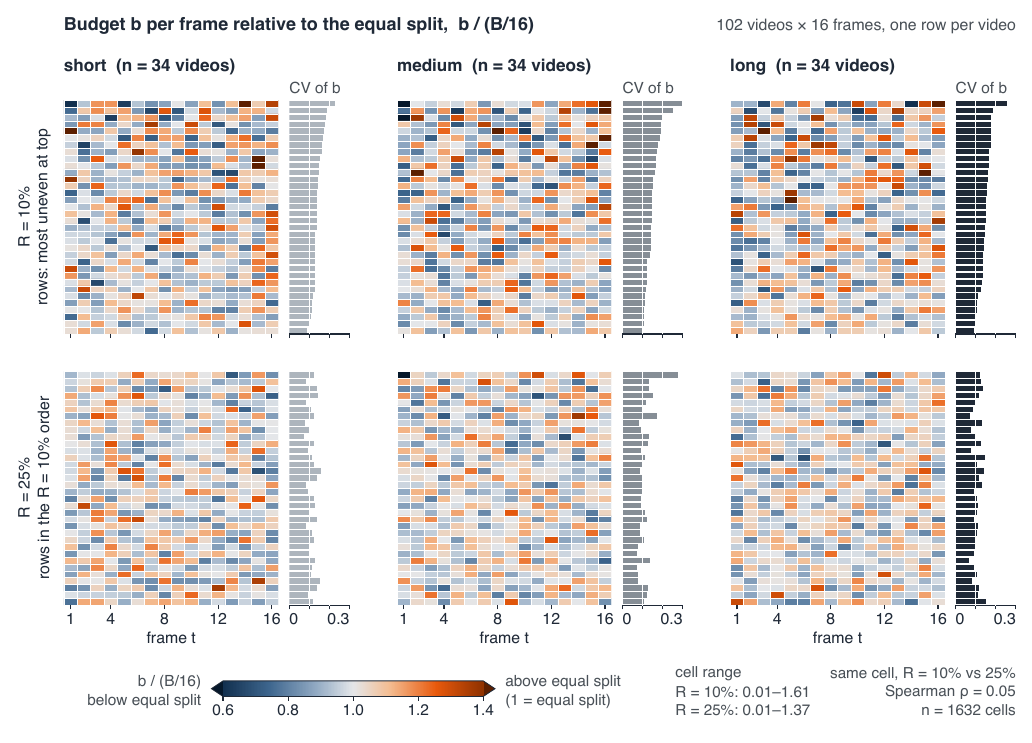}
  \caption{\textbf{Budget that CBA gives each frame}, relative to the
  equal split, $b_t/(B/L)$ with $L=16$, on the 102 videos of
  \cref{fig:ablation_robust} at $R=10\%$ (top) and $R=25\%$ (bottom). One row
  per video, grouped by duration and sorted by the coefficient of variation
  (CV) of $b$ at $R=10\%$; the bottom block keeps that order. The bars give
  the CV of each video.}
  \label{fig:ablation_alloc}
\end{figure*}

\begin{figure*}[t]
  \centering
  \includegraphics[width=\linewidth]{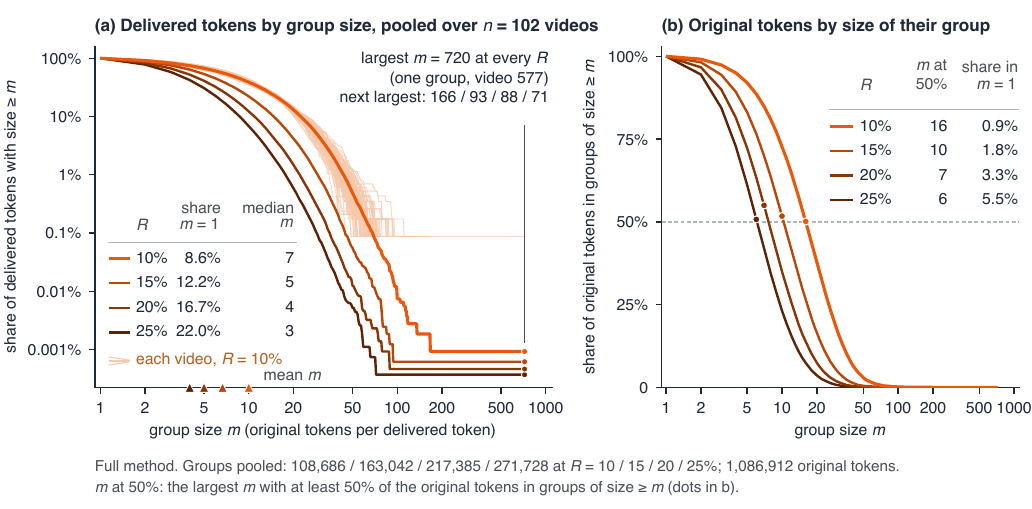}
  \caption{\textbf{Group sizes of the full method} on the 102 videos of
  \cref{fig:ablation_robust}, pooled, at four retention ratios. (a) Share of the
  delivered tokens whose group has at least $m$ members; the thin lines are
  single videos at $R=10\%$. (b) Share of visual tokens in
  groups of at least $m$ members.}
  \label{fig:ablation_sizes}
\end{figure*}

\noindent\textbf{Per-video diagnostics.}
\Cref{fig:ablation_robust} compares the full method with each replacement of
\cref{tab:ablation} on 102 Video-MME videos, one point per video. At
$R=10\%$ the full method has the lower relative first-layer read error on
all 102 videos against each replacement, 0.219 on average against 0.350 for
the projector-space metric (a), 0.274 for the equal split (b) and 0.271
without the bias (d). Over the four ratios it is lower on 99 to 102 of the
102 videos against every replacement, and the CBA split has the lower
quantization cost on all 102 videos, by 0.3\% to 0.4\% on average (c). The
read error here averages over the text tokens of the question; with the last
token, all text tokens or a sample of the visual tokens as queries, it is
also lower on 99 to 102 of the videos.

\noindent\textbf{Budget split.}
\Cref{fig:ablation_alloc} shows the budget CBA gives each
frame. At $R=10\%$, 54.1\% of the frames receive between 0.9 and 1.1 times
the equal share, and the median per-video CV of $b$ is 0.142; at
$R=25\%$ they are 64.8\% and 0.108.

\noindent\textbf{Group sizes.}
In \cref{fig:ablation_sizes}, the median group size is 7, 5, 4 and 3 at
$R=10\%$, 15\%, 20\% and 25\%, and 8.6\% to 22.0\% of the delivered tokens
are single tokens ($m=1$). Half of the visual tokens lie in groups of at
least 16 members at $R=10\%$ and of at least 6 members at $R=25\%$.

\begin{figure*}[t]
  \centering
  \includegraphics[width=\linewidth]{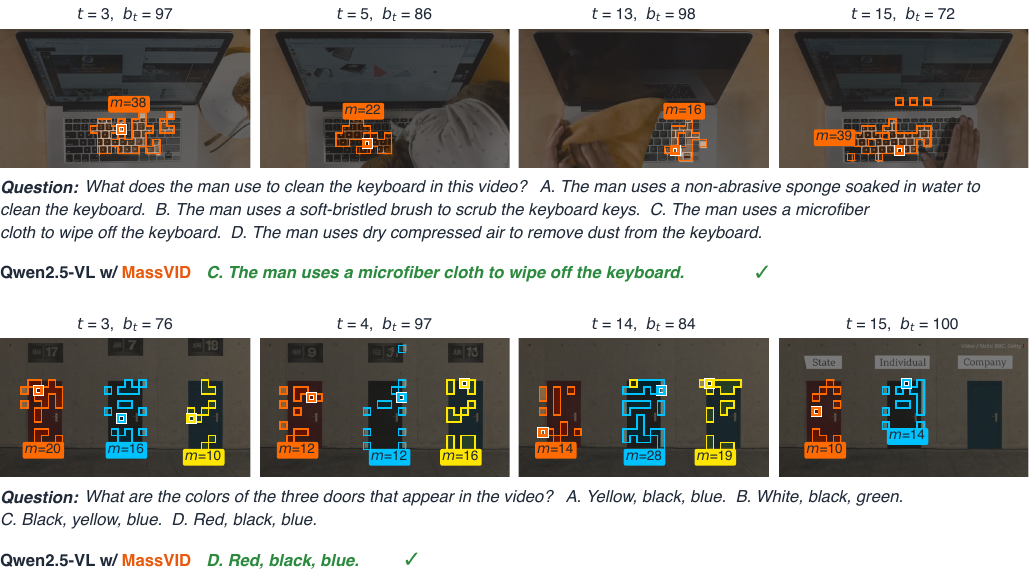}
  \caption{\textbf{What one delivered token covers.} Video-MME questions
  answered correctly by Qwen2.5-VL-7B with MassVID at $R=12.5\%$ (32 frames).
  Each row shows four frames with their index $t$ and the budget
  $b_t$ that CBA gives the frame. In each frame, a few groups selected by
  hand are shown in color; each is delivered to the language model as one
  token placed at the boxed patch and carrying the group size $m$. The
  question and the model's answer are given under each row.}
  \label{fig:ablation_groups}
\end{figure*}

\begin{figure*}[t]
  \centering
  \includegraphics[width=\linewidth]{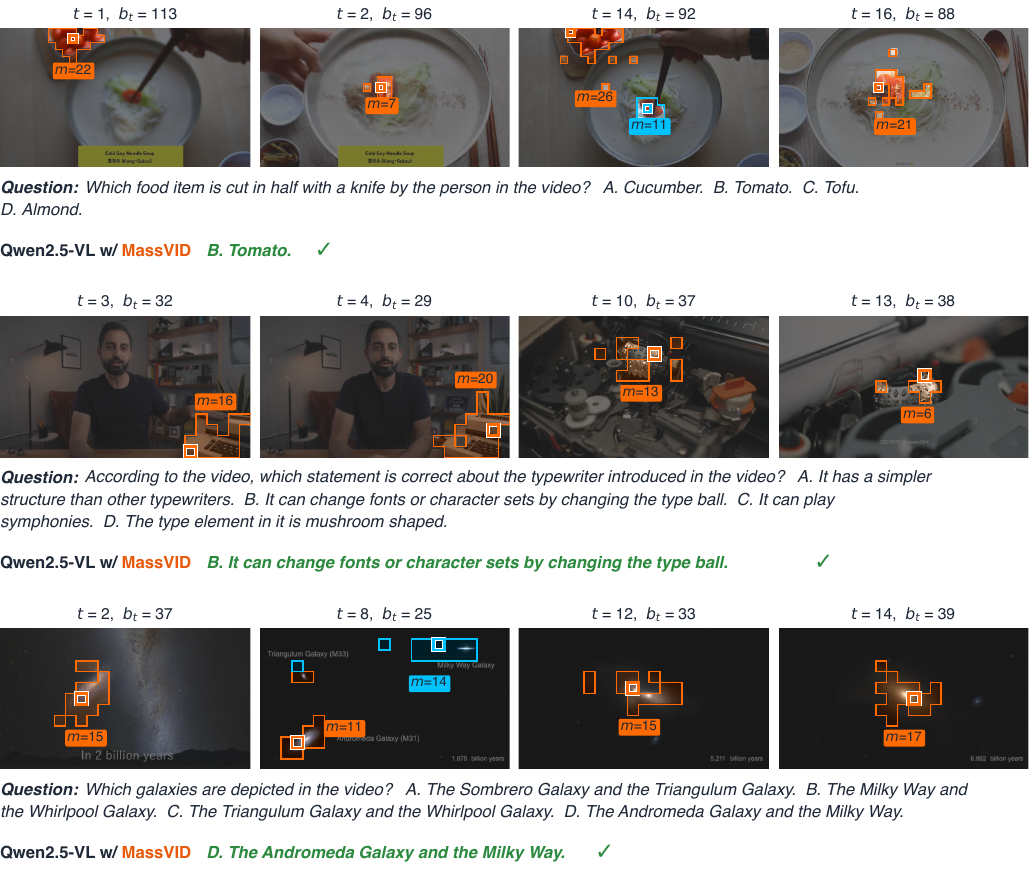}
  \caption{\textbf{What one delivered token covers} (continued from
  \cref{fig:ablation_groups}, same setting).}
  \label{fig:ablation_groups_b}
\end{figure*}

\noindent\textbf{Visualization of delivered groups.}
\Cref{fig:ablation_groups,fig:ablation_groups_b} show five more Video-MME
questions that MassVID answers correctly at $R=12.5\%$, in the setting of
\cref{fig:qualitative}, with a few of the delivered groups in four frames
of each video. Each highlighted group lies on the object the question asks
about, and the whole group reaches the language model as a single token: a
block of 16 to 39 keyboard keys, one token per door for the three doors
whose colors are asked, a box of cherry tomatoes ($m=22$ and $26$), the typewriter
in a wide shot ($m=16$ and $20$), and each of the two galaxies.

\noindent\textbf{Read error.}
The \emph{first-layer read error} is the norm of the difference between the
first-layer attention output on the delivered tokens, under the delivery of
the variant, and the output on all visual tokens, averaged over the text
tokens of the question; for the mass bias alone it is the quantity bounded
in \cref{eq:th_quant}. It is computed over the visual keys without the
rotary position embedding, with all heads together, and the \emph{relative}
read error divides it by the norm of the output on all visual tokens. The
read error is measured on 102 Video-MME videos, 34 from each duration group,
without using the answers.

\section{Additional Results}
\label{app:results}

\providecolor{mygray}{gray}{.92}
\begin{table}[t]
    \centering
    \small
    \setlength{\tabcolsep}{6pt}
    \renewcommand{\arraystretch}{1.2}
    \caption{\textbf{Metric and allocation ablations on Video-MME and
    EgoSchema} (Qwen2.5-VL-7B, 32 frames), with the variants of
    \cref{tab:ablation}. Video-MME is the overall accuracy, EgoSchema the
    Subset.}
    \label{tab:ablation_benchmarks}
        \begin{tabular}{l c c c}
            \toprule
            \textbf{Variant} & \textbf{$R$} & \textbf{Video-MME} & \textbf{EgoSchema} \\
            \midrule
            Metric $\rightarrow$ projector space &  & 50.7 & 52.0 \\
            Allocation $\rightarrow$ equal split &  & 52.7 & 54.6 \\
            \rowcolor{mygray} MassVID (full) & \multirow{-3}{*}{10\%} & \textbf{57.3} & \textbf{55.5} \\
            \hline
            Metric $\rightarrow$ projector space &  & 51.1 & 53.0 \\
            Allocation $\rightarrow$ equal split &  & 53.1 & 55.2 \\
            \rowcolor{mygray} MassVID (full) & \multirow{-3}{*}{25\%} & \textbf{61.2} & \textbf{62.7} \\
            \bottomrule
        \end{tabular}
\end{table}
\noindent\textbf{Ablations on EgoSchema.}
\Cref{tab:ablation} ablates the modules of MassVID on Video-MME.
\Cref{tab:ablation_benchmarks} repeats the metric and the allocation
replacements on EgoSchema. Each replacement lowers the accuracy on both
benchmarks and at both retention ratios.

\section{Evaluation Benchmarks}
\label{app:benchmarks}

The experiments use four multiple-choice video understanding benchmarks,
each run through its LMMs-Eval task~\citep{zhang2025lmms} under the
protocol of \citet{fan2026flashvid} (\cref{sec:exp_setup}).

\par\vskip 0pt plus 3\baselineskip\penalty-200\vskip 0pt plus -3\baselineskip
\noindent\textbf{Video-MME.}
Video-MME~\citep{fu2025video} has 900 videos from 6 domains and 30
subcategories, between 11 seconds and 1 hour long, in three duration groups
(short, medium and long) of 300 videos each. Every video comes with three
four-option questions, 2{,}700 in all. We evaluate without subtitles and
report each duration group and the overall accuracy.

\noindent\textbf{EgoSchema.}
EgoSchema~\citep{mangalam2023egoschema} has 5{,}031 five-option questions
on three-minute egocentric clips drawn from 250 hours of video. The answers
of 500 questions are public (Subset); the full set (Total) is scored by the
benchmark's evaluation server. We report both.

\noindent\textbf{LongVideoBench.}
LongVideoBench~\citep{wu2024longvideobench} has 3{,}763 videos of up to one
hour and 6{,}678 multiple-choice questions in 17 categories, each question
referring to a specific part of the video. We use the validation split
(1{,}337 questions) with the video frames only, without subtitles.

\noindent\textbf{MVBench.}
MVBench~\citep{li2024mvbench} has 20 temporal understanding tasks of 200
multiple-choice questions each, built from existing video datasets. We
evaluate 19 of the tasks (3{,}800 questions) and report the accuracy over
all questions.

\section{Implementation Details}
\label{app:implementation}

\subsection{Evaluation protocol}
\label{app:implementation_protocol}

\begin{table}[t]
    \centering
    \footnotesize
    \setlength{\tabcolsep}{4pt}
    \renewcommand{\arraystretch}{1.15}
    \caption{\textbf{Settings of our runs.} The first three groups hold for
    both backbones, all benchmarks and all retention ratios.}
    \label{tab:hyperparams}
    \begin{tabular}{@{}l l@{}}
        \toprule
        \textbf{Setting} & \textbf{Value} \\
        \midrule
        \multicolumn{2}{@{}l}{\textit{Inference}} \\
        Framework & LMMs-Eval~\citep{zhang2025lmms} \\
        GPU & NVIDIA A100 80G \\
        Batch size & 1 \\
        Decoding & greedy (no sampling, 1 beam) \\
        Temperature, top-$p$ & 0, 1.0 \\
        Max.\ new tokens & 16 (LongVideoBench: 32) \\
        Random seeds & 0 (Python), 1234 (NumPy, PyTorch) \\
        \midrule
        \multicolumn{2}{@{}l}{\textit{Input}} \\
        Frames per video & 32 \\
        Min.\ pixels per frame & $256\cdot28^2=200{,}704$ \\
        Max.\ pixels per frame & $2048\cdot28^2=1{,}605{,}632$ \\
        Prompt & default of each LMMs-Eval task \\
        Subtitles & not used \\
        \midrule
        \multicolumn{2}{@{}l}{\textit{MassVID}} \\
        Metric & RMSNorm, key and value projections \\
               & of the first decoder layer \\
        Value weight $\gamma_v$ & 1 \\
        Seed of the farthest-point pass & token farthest from the frame mean \\
        Tokens per frame & at least 1, no cap ($b_{\max}=N_f$) \\
        Mean rank $\bar n$ of the bias & 16 per group \\
        Layers with the bias & all, in prefilling and decoding \\
        Attention implementation & SDPA (language model), \\
               & FlashAttention-2 (vision tower) \\
        \midrule
        \multicolumn{2}{@{}l}{\textit{FlashVID on Qwen3-VL-8B}} \\
        Segmentation & dynamic, at least 4 segments \\
        Token selection weight $\alpha$ & 0.7 \\
        Merging threshold $T_\tau$ & 0.8 \\
        \bottomrule
    \end{tabular}
\end{table}
All our runs use LMMs-Eval~\citep{zhang2025lmms} on NVIDIA A100 80G GPUs,
with the default prompt of each task, batch size 1 and greedy decoding;
\cref{tab:hyperparams} lists the settings. Every video is given to the
model as 32 frames. The pixel bounds of a frame are $256\cdot28^2$ and
$2048\cdot28^2$, the default values of the released FlashVID code for
Qwen2.5-VL-7B, and we use them for both backbones. The vanilla rows run the
same model on the same frames and pixel bounds without compression.

\subsection{Compared baselines}
\label{app:implementation_baselines}

\noindent\textbf{Qwen2.5-VL-7B.}
The vanilla and baseline rows of this backbone in
\cref{tab:published} are quoted from \citet{fan2026flashvid}, who evaluate them in LMMs-Eval with the same
frame count and pixel bounds; we did not rerun them. The MassVID
rows are ours.

\noindent\textbf{Qwen3-VL-8B.}
The vanilla and FlashVID rows are our runs of the released FlashVID code
with the settings of its Qwen3-VL script (\cref{tab:hyperparams}).

\subsection{MassVID}
\label{app:implementation_massvid}

The same setting is used for both backbones, all benchmarks and all
retention ratios; nothing in it is trained or calibrated.

\noindent\textbf{Where it runs.}
The compression of \cref{alg:massvid} runs once per video, on the visual
tokens that enter the language model. Text tokens are untouched.

\noindent\textbf{Metric.}
The lift of \cref{eq:lift} uses the RMSNorm and the key and value
projections of the first decoder layer, with $\gamma_v=1$.

\noindent\textbf{Allocation and quantization.}
Each frame runs one farthest-point pass that starts from the token farthest
from the frame's mean. Every frame keeps at least one token and has no
cap ($b_{\max}=N_f$). Each delivered token sits at its seed's position.

\noindent\textbf{Delivery.}
The bias of \cref{eq:quadbias} is computed per key head, with a mean rank
of $\bar n=16$ per group, and is added to the attention mask of every
decoder layer, in prefilling and in decoding. Since the bias needs an
additive attention mask, the language model runs under SDPA; the vision
tower stays on FlashAttention-2~\citep{dao2024flashattention2}.

\subsection{Token budget}
\label{app:implementation_budget}

For a video with $N$ visual tokens, MassVID delivers
$B=\mathrm{round}(RN)$ tokens, and every decoder layer processes all of
them, so the retention ratio is $R$ at every layer. For FlashVID, $R$ is the
number of visual tokens averaged over the decoder layers, as a fraction of
$N$~\citep{fan2026flashvid}. The two budgets give the same language-model cost:
at $R=10\%$ both methods take 8.1~TFLOPs in \cref{tab:efficiency}.

\noindent\textbf{FLOPs.}
The TFLOPs of \cref{tab:efficiency} follow the count of
\citet{fan2026flashvid}. For a decoder with hidden dimension $d$,
intermediate dimension $d_{\mathrm{ff}}$, $h$ attention heads and $g$
key/value heads, one layer on a sequence of $n$ tokens takes
\begin{equation}
  \label{eq:flops}
  \mathrm{FLOPs}(n)=2nd^2\,(1+g/h)+2n^2d+3nd\,d_{\mathrm{ff}},
\end{equation}
and the cost of a video is the sum of $\mathrm{FLOPs}(n_\ell)$ over the
decoder layers, where $n_\ell$ is the number of tokens that enter layer
$\ell$ in the run. Qwen2.5-VL-7B has 28 layers with $d=3584$,
$d_{\mathrm{ff}}=18944$, $h=28$ and $g=4$.

\end{document}